%% file: main.tex
\documentclass[table]{ai2style/ai2}
\usepackage{amsmath,amssymb}
\usepackage{pifont}
\usepackage{tabularx}

\usepackage{xspace}
\newcommand{\method}{DR-Anything\xspace}
\newcommand{\model}{DR-Tulu2-4B\xspace}

\definecolor{ai2green}{HTML}{005340}
\definecolor{ai2pinkdim}{HTML}{F263A6}
\newcommand{\pinkbold}[1]{\textcolor{ai2pinkdim}{\textbf{#1}}}
\definecolor{subsetshade}{HTML}{E7EEEE}
\usepackage{tcolorbox}
\definecolor{envweb}{HTML}{A9DFD7}
\colorlet{envfin}{ai2pink!30}
\definecolor{envsci}{HTML}{FFF1B8}
\newtcbox{\envtag}[1]{on line, colback=#1, colframe=#1, boxrule=0pt, arc=1.5pt, boxsep=0pt, left=2pt, right=2pt, top=1pt, bottom=0.5pt, fontupper=\sffamily}
\newcommand{\bc}{\envtag{envweb}{General Web}\xspace}
\newcommand{\fin}{\envtag{envfin}{Finance}\xspace}
\newcommand{\sci}{\envtag{envsci}{Science}\xspace}
\definecolor{envwebframe}{HTML}{2B8C86}
\newtcbox{\rettag}[1]{on line, colback=white, colframe=#1, boxrule=0.6pt, arc=1.5pt, boxsep=0pt, left=2pt, right=2pt, top=0.6pt, bottom=0.1pt, fontupper=\sffamily}

\newcommand{\allenAiAff}{\raisebox{.21em}{\hspace{.03em}\includegraphics[height=.58em]{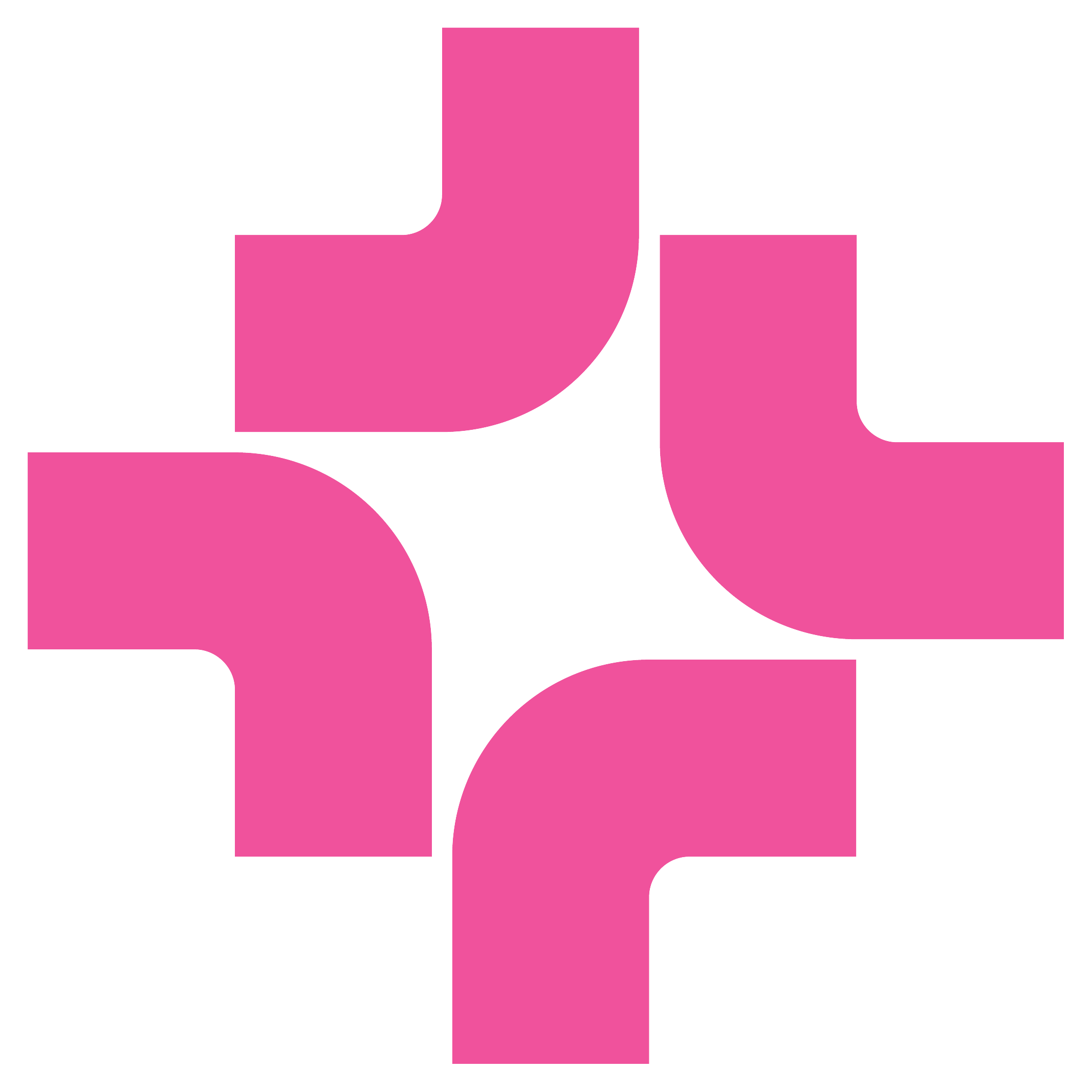}}}
\newcommand{\uwAff}{\raisebox{.18em}{\hspace{.02em}\includegraphics[height=.58em]{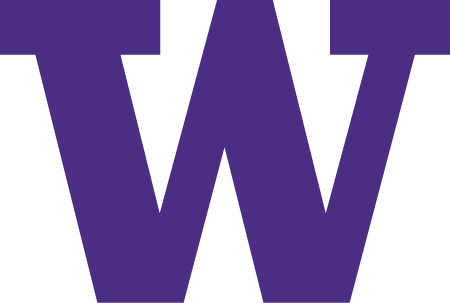}}}
\newcommand{\waterlooAff}{%
  \raisebox{.18em}{\hspace{.02em}\includegraphics[height=.58em]{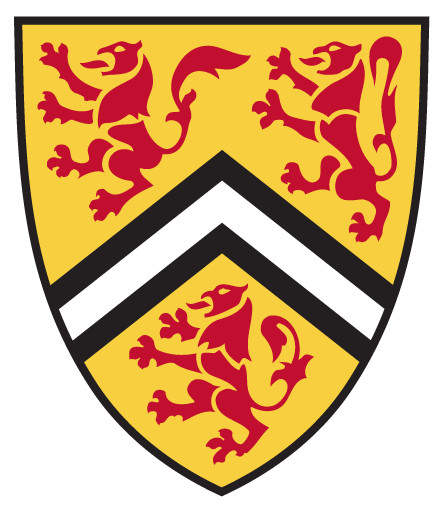}}}
\newcommand{\cmuAff}{%
  \raisebox{.18em}{\hspace{.02em}\includegraphics[height=.58em]{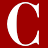}}}
\newcommand{\commaAff}{\raisebox{.28em}{\hspace{.02em}\scalebox{0.7}{\textbf{,}\hspace{0.1em}}}}
\newcommand{\huggingface}{\raisebox{-1.5pt}{\includegraphics[height=1.05em]{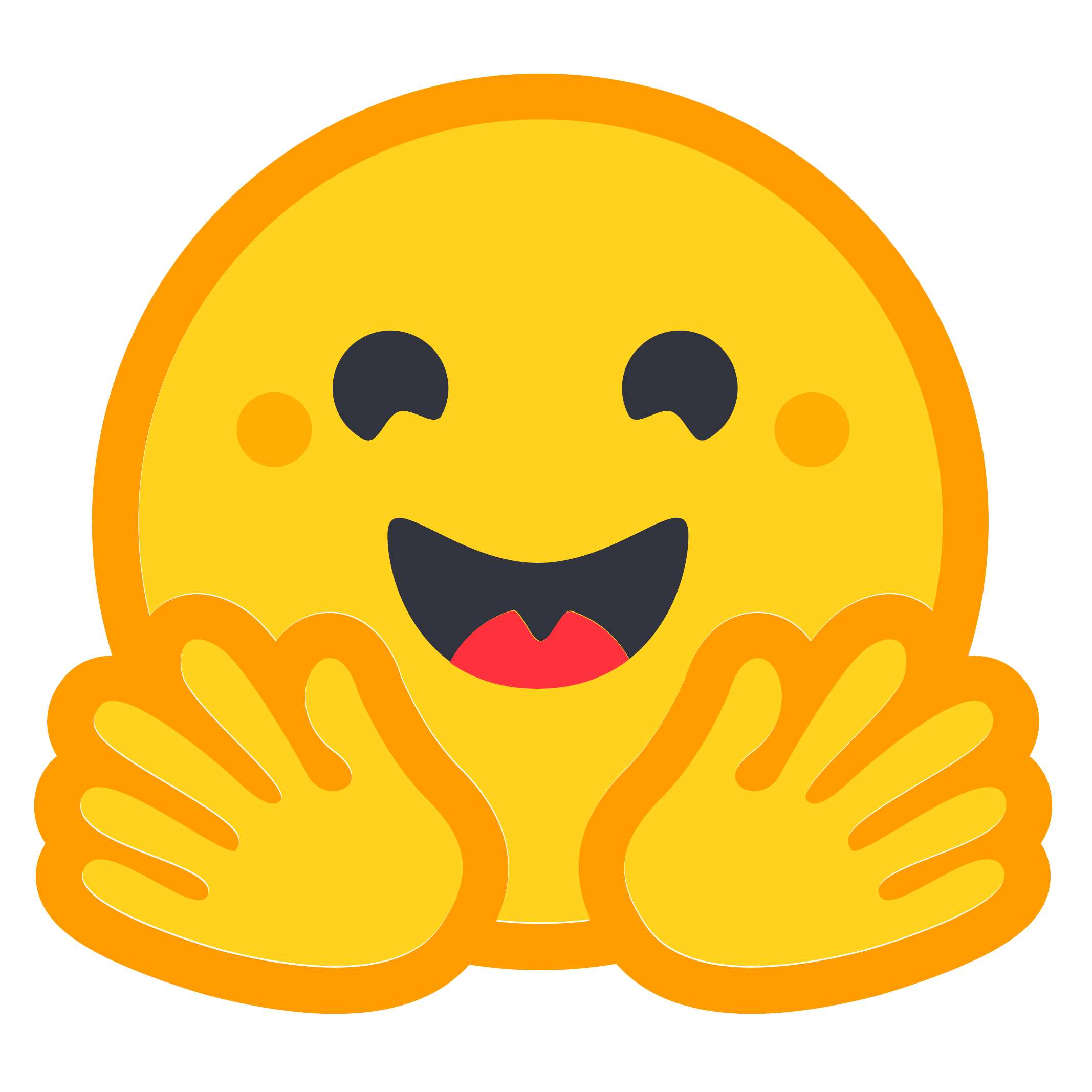}}\xspace}
\newcommand{\github}{\raisebox{-1.5pt}{\includegraphics[height=1.05em]{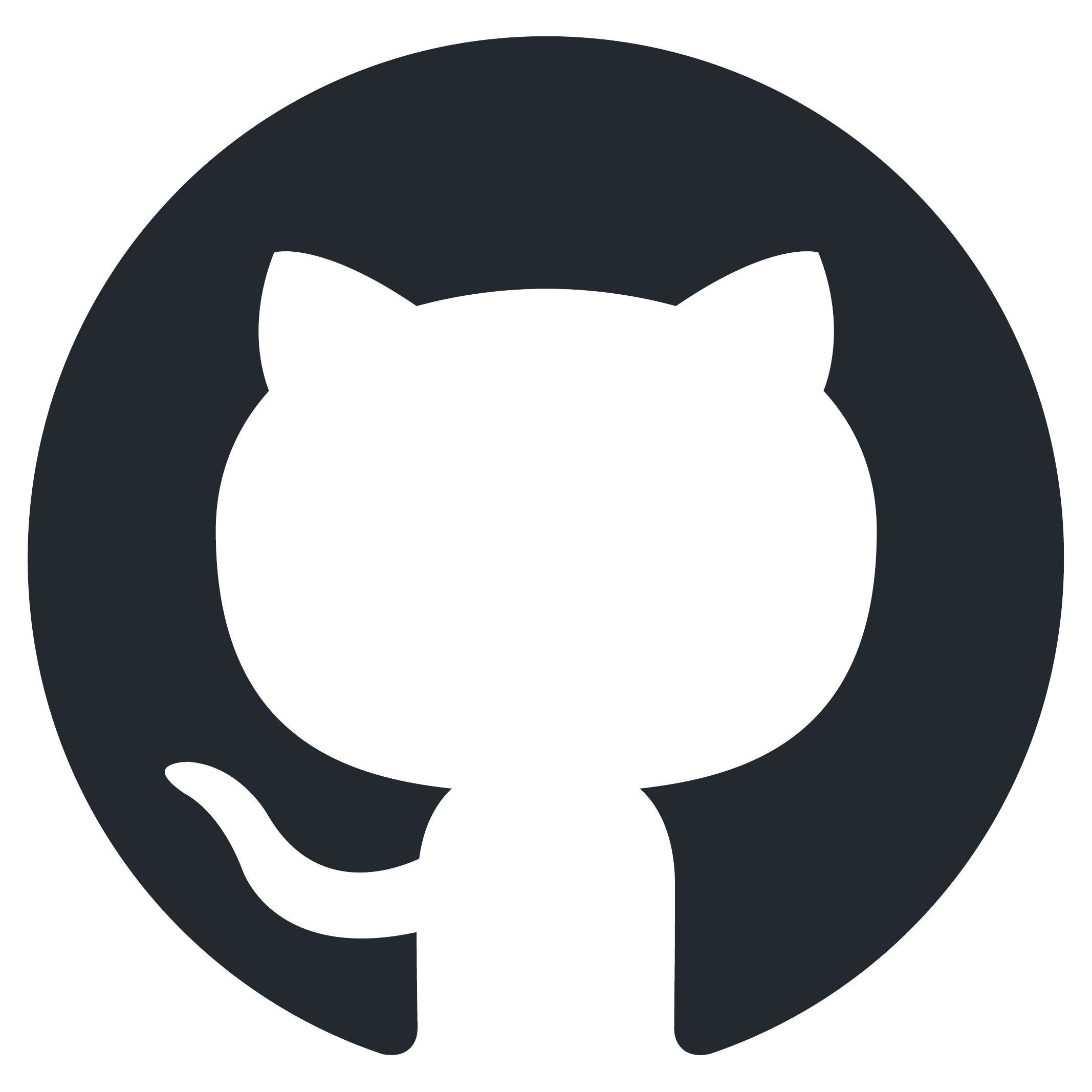}}\xspace}

\newcommand{\bcbm}{\ensuremath{\pi_{\text{BM25}}}\xspace}
\newcommand{\bcqe}{\ensuremath{\pi_{\text{Qwen3-Emb}}}\xspace}
\title{DR Tulu 2: Scaling Simulated \\ Environments for Deep Research Agents}

\authorOne[\allenAiAff\commaAff\waterlooAff]{Zijian Chen}
\authorOne[\allenAiAff\commaAff\uwAff]{Gonçalo Faria}
\authorOne[\uwAff]{Jingming Zhuo}
\authorOne[\uwAff]{Rulin Shao}
\authorTwo[\allenAiAff]{Shashank Gupta}
\authorTwo[\waterlooAff]{Dongfu Jiang}
\authorTwo[\uwAff]{Luke Zettlemoyer}
\authorTwo[\uwAff]{Pang Wei Koh}
\authorThree[\allenAiAff\commaAff\uwAff]{Noah A. Smith}
\authorThree[\allenAiAff]{Faeze Brahman}
\authorThree[\allenAiAff]{Pradeep Dasigi}
\authorThree[\allenAiAff\commaAff\cmuAff]{Akari Asai}

\affiliation[\allenAiAff]{Allen Institute for AI}
\affiliation[\uwAff]{University of Washington}
\affiliation[\waterlooAff]{University of Waterloo}
\affiliation[\cmuAff]{Carnegie Mellon University}

\abstract{

Long-horizon reinforcement learning (RL) for Deep Research agents is challenging to scale. Repeated live web search API calls make long rollouts slow and costly, and synthesizing realistic tasks beyond entity-centric web questions remains difficult. 
Inspired by automatic environment construction for coding agents,
we introduce \pinkbold{\method}, a framework that \textit{co-designs} research tasks and simulated search environments for long-horizon RL. Given a document collection and a small set of seeds, \method uses a Deep Research agent to synthesize questions and verifiers grounded in the collection, and expands the local search corpus with web pages an agent is likely to issue queries for.  
We use \method to construct training environments for general web search, finance, and science. Local retrieval reduces search wait time per rollout 233-fold, enabling substantially higher training throughput without per-query API fees. We observe no sim-to-real gap across the three domains, with agents trained in simulation matching the performance of those trained using live search. 
Trained entirely in these simulated environments, our model,  \pinkbold{\model}, sets a new state of the art among open Deep Research agents on 9 of 10 diverse benchmarks, outperforming specialized agents nearly 10$\times$ its size and on par with general models nearly 100$\times$ its size.

}

\newtcbox{\linkpill}{on line, colback=white, colframe=ai2pink!45, boxrule=0.6pt, arc=7pt, boxsep=0pt, left=5pt, right=6pt, top=2.2pt, bottom=2pt, fontupper=\sffamily\small}
\metadata[]{%
    \mbox{%
        \href{https://github.com/allenai/dr-tulu2}{\linkpill{\github\,\textbf{Code}}}\hspace{0.5em}%
        \href{https://huggingface.co/allenai/DR-Tulu2-4B}{\linkpill{\huggingface\,\textbf{Model}}}\hspace{0.5em}%
        \href{https://huggingface.co/collections/allenai/dr-tulu2}{\linkpill{\huggingface\,\textbf{Data}}}%
    }%
}

\renewcommand{\mymaketitle}{%
  \begingroup
  \setlength{\parindent}{0pt}%
  \setlength{\parskip}{0pt}%
  {\setstretch{1.08}\Huge\titlelist\par}%
  \vspace{0.35cm}%
  \begin{minipage}[t]{\linewidth}
    \RaggedRight
    \authorlistOne\par
    \ifdefempty{\authorlistTwo}{}{\vspace{0.15cm}\authorlistTwo\par}%
    \ifdefempty{\authorlistThree}{}{\vspace{0.15cm}\authorlistThree\par}%
    \ifdefempty{\authorlistFour}{}{\vspace{0.15cm}\authorlistFour\par}%
    \ifdefempty{\authorlistFive}{}{\vspace{0.15cm}\authorlistFive\par}%
  \end{minipage}\par
  \vspace{0.15cm}%
 {\small
  \textsuperscript{\allenAiAff}Allen Institute for AI\enspace
  \textsuperscript{\waterlooAff}University of Waterloo\enspace
  \textsuperscript{\uwAff}University of Washington\enspace
  \textsuperscript{\cmuAff}Carnegie Mellon University\par
}
  \ifdefempty{\contributionlist}{}{\vspace{0.2cm}\contributionlist\par}%
  \ifdefempty{\metadatalist}{}{\vspace{0.25cm}\metadatalist\par}%
  \vspace{0.35cm}%
  \begin{tcolorbox}[
    enhanced,frame hidden,left=0.5cm,right=0.5cm,
    top=0.5cm,bottom=0.5cm,arc=3.5pt,colback=ai2background,
    before skip=0pt,grow to left by=1.5pt,grow to right by=1.5pt,
    overlay={\node[anchor=north east,at=(frame.north east),
      xshift=-0.5cm,yshift=-0.45cm]
      {\includegraphics[width=1.57cm]{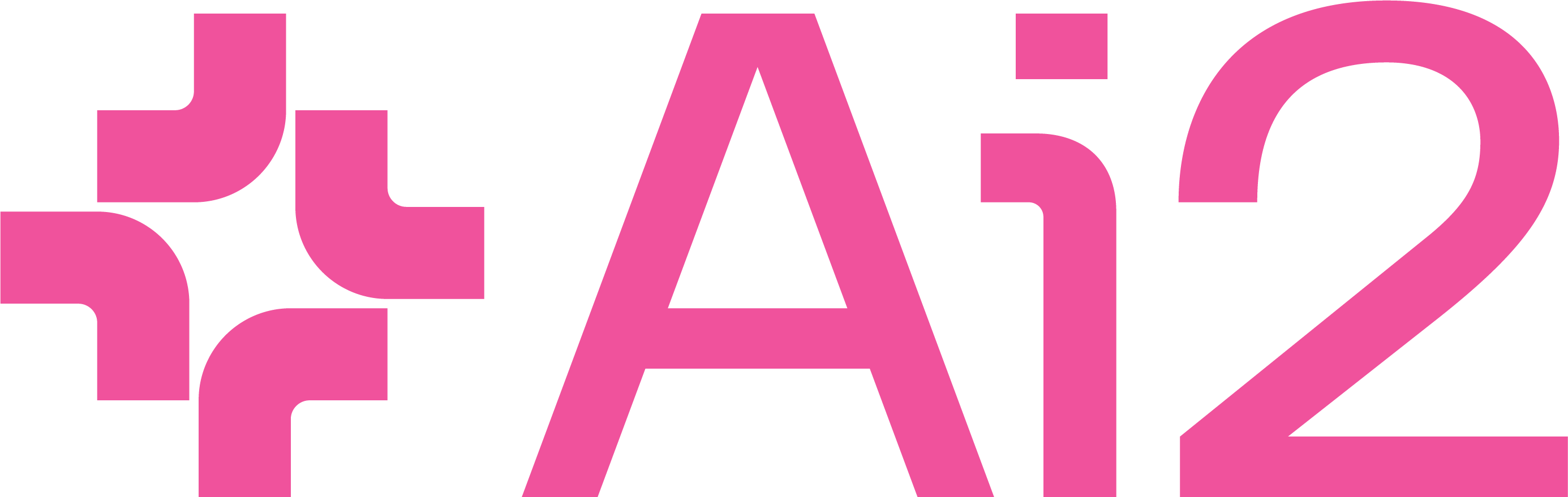}};}]
    {\Large\sffamily\bfseries Abstract\par}
    \vspace{0.5cm}%
    \abstractlist\par
  \end{tcolorbox}
  \endgroup
  \FloatBarrier
  \setlength{\parskip}{5.5pt}%
}

\begin{document}
\maketitle

\input{sections/intro}
\input{sections/related_work}

\input{sections/method}

\input{sections/model}

\input{sections/experiments}
\input{sections/environment_design}

\input{sections/conclusion}

\section*{Acknowledgments}
This material is based upon work supported by the National Science Foundation under Award No. 2413244. 
This work was supported in part by the AI2050 program at Schmidt Sciences (Grant G-26-71533) and a gift from BMY. 
We thank Hannaneh Hajishirzi for her early feedback and Hamish Ivison for helping us set up the training infrastructure. We thank Xueguang Ma, Teng Xiao, Minheng Wang, and Taira Anderson for their helpful discussions.

\bibliographystyle{abbrvnat}
\bibliography{references}

\clearpage
\appendix
\input{sections/appendix}

\end{document}

%% file: sections/intro.tex
\input{figures/teaser}

\section{Introduction}
\label{sec:introduction}

Deep Research agents have emerged as a new dominant interface between users and information~\citep{openai-deep-research}: given a user question, an agent iteratively issues queries to a retriever, receiving search results from a candidate corpus as observations, until arriving at an answer~\citep{react}. 
Training such an agent with reinforcement learning (RL) requires a set of training questions and verifiers, together with a search environment, in which the agent learns to solve the questions.
Scaling this training across domains remains challenging. A single rollout often requires hundreds of searches, quickly driving up API costs, with rate limits and failures hampering throughput to the point where adding compute no longer speeds up training~\citep{drtulu}. Prior efforts employ off-the-shelf local indices built from Wikipedia~\citep{search-r1} or a large amount of web documents~\citep{openresearcher}, which often underperform those trained with live search~\citep{literesearcher,openresearcher}. 
Moreover, existing methods for constructing tasks in local search environments focus largely on entity-centric questions with short, verifiable answers, which does not readily extend to research tasks in different domains.

In adjacent agentic use cases such as coding, much of the recent progress has come from pipelines that automatically turn software repositories into both training questions and executable coding environments~\citep{swe-gym,swe-smith}, enabling reproducible and controllable RL training. 
Inspired by this approach, we introduce \pinkbold{\method}, a framework that starts from a document collection and uses Deep Research agents to \textit{co-design} training tasks and local, simulated search environments for Deep Research agents.
Given a collection of documents of interest, and as few as 100 seeds such as target entities or user queries,
a Deep Research agent explores the collection from each seed to gather privileged information,
from which it writes a training question and its verifier;
\method then co-designs a \emph{local} search environment around these questions by simulating the queries an agent is likely to issue, and performing a one-time fetch on the web.
While prior work has reported a sim-to-real gap for agents trained with local search~\citep{pokee}, we observe no such gap with \method. By using web search only during environment construction, \method reduces search API costs 260-fold and average search wait per rollout 233-fold (Figure~\ref{fig:teaser}, middle right). Further, local retrieval enables unbounded RL throughput scaling with respect to rollout GPUs without API rate limits (Figure~\ref{fig:teaser}, bottom right). 

With automatic construction, \method enables building many diverse environments without hand-engineering each one by processing diverse document collections. We instantiate \method to create three environments across general web search, financial filing investigation, and scientific literature synthesis. We train our model \pinkbold{\model} in these three environments starting from Qwen3.5-4B~\citep{qwen35} using only RL, with no SFT distillation from a teacher model.
\model reaches 44.6\% on BrowseComp~\citep{browsecomp}, 57.8\% on FinSearchComp~\citep{finsearchcomp}, and 39.0\% on FrontierScience-Research~\citep{frontierscience}.
Across ten Deep Research benchmarks, it averages 49.3, against 39.6 for the strongest prior open Deep Research agent, outperforming agents nearly 10$\times$ its size~\citep{tongyi-dr,quest} and coming within 0.9 points of Qwen3.5-397B, nearly 100$\times$ its size.

Our analysis identifies what makes a simulated search environment effective and shows that training across diverse environments improves performance even on research tasks outside the training domain. With the training questions held fixed, expanding the corpus with web pages mined by \method yields higher performance than training on a fixed local corpus such as Wikipedia. Surprisingly, training with a weaker retriever also leads to more persistent search and higher live-web accuracy than training with a stronger dense retriever. As we sequentially train our model in science and finance environments, average performance continues to improve, with gains on benchmarks both within and beyond the training domains. These results highlight the value of mining document collections from new domains to broaden the research capabilities of Deep Research agents. 

In summary, our contributions are:
\begin{itemize}
    \item We introduce \pinkbold{\method}, a framework that uses Deep Research agents to automatically build training questions, verifiers, and local training environments 
    for Deep Research agents.
    \item We train \pinkbold{\model} from Qwen3.5-4B through RL without distillation 
    on a sequence of \method-constructed environments, achieving state-of-the-art results among open Deep Research agents at a fraction of the cost.
    \item We analyze the design of training environments, finding that our simulated environments with local search
    transfer to the real live web search environment
    with no sim-to-real gap.
    \item We fully open-source our model, infrastructure, and training environments.
\end{itemize}

%% file: figures/teaser.tex
\begin{center}\begin{minipage}{\linewidth}
\centering
\includegraphics[width=\linewidth]{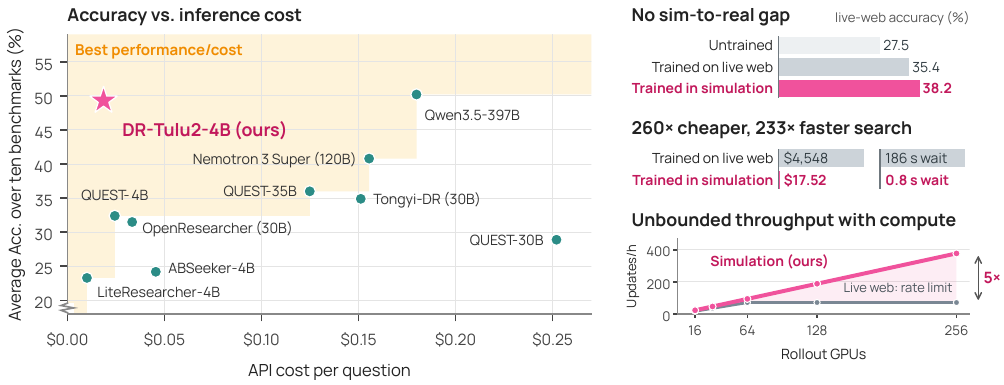}
\captionof{figure}{\textbf{Left:} Average accuracy over the ten benchmarks in Table~\ref{tab:main-results} against API cost per question (Appendix~\ref{app:cost}); the shaded region contains every point no baseline beats on both. Among the open Deep Research agents shown, \model, LiteResearcher-4B, and OpenResearcher (30B) use local search environments during training, while Tongyi-DR, the QUEST models, and ABSeeker-4B use live web search APIs. \textbf{Right:} Training in \method environments compared with training on the live web, over our three environments: live-web accuracy after training (Figure~\ref{fig:sim-corpus}a), search API cost and wait time, and throughput against scaling rollout GPUs (Section~\ref{sec:model-horizon}).
}
\label{fig:teaser}
\end{minipage}\end{center}

%% file: sections/related_work.tex
\section{Related Work}
\label{sec:related-work}

\paragraph{Training Deep Research on Web APIs.}
Retrieval-augmented generation~\citep{rag} has evolved into agents that interleave multi-hop search with reasoning~\citep{selfrag}, further accelerated by reinforcement learning (RL) into Deep Research agents~\citep{openai-deep-research,search-r1,tongyi-dr}.
Recent works explore constructing the training questions for RL: collecting and filtering real user queries~\citep{drtulu}, synthesizing harder, more obfuscated short-answer questions~\citep{websailor,orbit}, and synthesizing long-form tasks guided by rubrics~\citep{quest}. Yet, the search environment during training is typically outsourced to a third-party web search API~\citep{tongyi-dr,drtulu,quest,abseeker,deepresearcher}, whose cost, rate limits, and behaviour lie outside the developer's control, posing significant challenges for scaling long-horizon RL~\citep{drtulu}.

\paragraph{Training Deep Research in Local Search Environments.}
Training with a local datastore, an alternative to third-party web search APIs, removes the cost and infrastructure bottlenecks that constrain RL. 
Many works take an off-the-shelf datastore: a Wikipedia snapshot~\citep{search-r1,search-and-refine,meta-rl,asearcher}, or millions of general web pages from a processed pre-training corpus~\citep{openresearcher}.
Some construct the corpus themselves, but as a one-shot alternative to training on the web, as opposed to studying the construction choices, or demonstrating that their environment raises no gap with training on the live web~\citep{literesearcher,harness1}.
In fact, training in local environments is widely believed to fall short of training on the live web when the agent is ultimately deployed on the web~\citep{pokee,deepresearcher,quest}.
Moreover, existing local environment training target only entity-centric, short-form tasks that require a rigid structure.
In contrast, \method enables constructing local environments for both rigid short-form and long-form tasks, and performs an explicit controlled study across tasks to demonstrate that agents trained in simulation can match the live-web performance of agents trained on the same questions using live search.

\paragraph{Environment Construction in Adjacent Fields.}
Unlike Deep Research training, where the environment is often outsourced to third-party web search APIs, for coding and terminal agents, an executable container environment is a native part of the training data, and much recent progress has come from constructing such environments automatically and at scale~\citep{swe-gym,swe-smith,swe-rebench,tmax,aggarwal2026gym}.
SWE-smith~\citep{swe-smith}, for instance, converts a code repository into an executable environment and synthesizes bugs inside it, so that each task is created and solved in the very same environment.
Tasks and environments are thus co-designed, and diverse repositories yield diverse training data.
Deep Research lacks a counterpart: an automatic approach that converts a diverse collection of documents into training questions together with the accompanying search environments in which they are solved.

%% file: sections/method.tex
\section{\method: Constructing Training Environments for Deep Research Using Deep Research}
\label{sec:method}
\input{figures/method_overview}

Analogous to coding agents building training environments for coding agents~\citep{swe-smith}, we introduce \method, a framework that automatically synthesizes training environments for Deep Research agents using Deep Research agents.
Given a collection of documents and a set of seed topics of interest, \method automatically constructs everything that RL training requires: training questions, verifiers, and a co-designed search environment mined from the queries an agent would issue.
Figure~\ref{fig:method-overview} shows a real example.
We first formulate Deep Research training (Section~\ref{sec:method-formulation}), then describe how \method constructs questions and verifiers (Section~\ref{sec:method-tasks}) and the search environment (Section~\ref{sec:method-env}).

\subsection{Task Formulation and Overview}
\label{sec:method-formulation}

\paragraph{Deep Research Training.}

We formulate Deep Research following the ReAct~\citep{react} paradigm: Given a question $q$, a Deep Research agent iteratively interacts with a search environment $\mathcal{E}$ over $T$ turns, forming a trajectory of the form $\mathcal{H}_T =(\tau_1, a_1, o_1, \ldots, \tau_T, a_T)$, where each turn $1 \leq i \leq T-1$ consists of reasoning $\tau_i$, action $a_i$, and receiving observation $o_i \gets \mathcal{E}(a_i)$, eventually leading to a final response $a_T$.

To train the agent with RL following GRPO~\citep{grpo}, at each update, the agent rolls out a group of trajectories for each question $q$ in a batch, interacting with the search environment $\mathcal{E}$ at every turn.
Each trajectory's final response $a_T$ receives an outcome reward based on some verifier $v$, such as an LLM judge scoring with a reference answer or a set of rubrics, and the agent is updated based on its reward relative to the group mean (more details in Section~\ref{sec:model-rl}).

The search environment $\mathcal{E} = (\mathcal{D}, \mathcal{R})$ consists of a corpus of documents $\mathcal{D}$ and a retriever $\mathcal{R}$, handling two kinds of actions $a_i$ during training: (1) search, which issues a query to be executed by the retriever $\mathcal{R}$, returning the top-ranked documents from the corpus $\mathcal{D}$; and (2) browse, which reads a document from $\mathcal{D}$. 
Training a Deep Research agent thus requires a question $q$, a verifier $v$, and a search environment $\mathcal{E}$.

\paragraph{Constructing local, simulated training environments automatically.}
Prior work typically train on general web search questions, against a third-party web search API as the environment, where the corpus is the live web, and the retriever is the API's opaque web search algorithm. Yet, this lack of control over the environment challenges scaling RL training, and prevents further designing better environments that shape agent training~\citep{drtulu}. 

\method instead takes a collection of documents of interest $\mathcal{D}_0$ and a set of seeds $S = \{s_j\}_{j=1}^{M}$, constructing a set of questions $\{q_j\}_{j=1}^{M}$ and corresponding verifiers $\{v_j\}_{j=1}^{M}$, together with a \emph{local} search environment $\mathcal{E}$:
\begin{equation*}
(\mathcal{D}_0, S) \;\longmapsto\;
\Bigl(
    \underbrace{\{(q_j, v_j)\}_{j=1}^{M}}_{\text{questions and verifiers}},
    \quad
    \underbrace{\mathcal{E} = (\mathcal{D}, \mathcal{R})}_{\text{search environment}}
\Bigr).
\end{equation*}
This setup mirrors environment construction for coding agents~\citep{swe-smith}: given a codebase of interest $\mathcal{D}_0$ and a set of target functions or classes as seeds $S$, a coding agent constructs a set of task descriptions $\{q_j\}_{j=1}^{M}$ and corresponding unit tests $\{v_j\}_{j=1}^{M}$, together with an executable container environment $\mathcal{E}$. Similarly, in \method, a Deep Research agent takes a collection of documents of interest $\mathcal{D}_0$ and a set of seeds $S$ such as target entities or real user queries, constructing a set of questions $\{q_j\}_{j=1}^{M}$ and corresponding reference answers or rubrics $\{v_j\}_{j=1}^{M}$, together with a local search environment $\mathcal{E} = (\mathcal{D}, \mathcal{R})$.

\subsection{Synthesizing Questions and Verifiers}
\label{sec:method-tasks}

Starting from each seed $s_j$, such as a target entity or a real user query, \method uses a Deep Research agent to construct a question, in two steps. (1) The agent explores the collection of interest $\mathcal{D}_0$, iteratively searching and reading documents to collect a list of facts $F_j = \{(f_i, d_i)\}_{i=1}^{K}$, where each fact $f_i$ is supported by a document $d_i \in \mathcal{D}_0$. (2) The agent writes a question $q_j$ that requires the facts to answer, together with its verifier $v_j$: a reference answer for short-form questions, or a set of rubrics for long-form ones.

Here, the collected facts $F_j$ serve as privileged information for question construction: with a broad list of facts, the construction agent may selectively choose facts and form connections among them to create a question $q_j$ and its verifier $v_j$, while the agent in training receives only the question $q_j$ and must find this evidence and its connections through search during RL rollouts. Further, we note that because each question is written from facts with supporting documents, it is grounded in $\mathcal{D}_0$ by construction: its supporting documents $\{d_i\}_{i=1}^{K} \subseteq \mathcal{D}_0$ contain what is needed to solve it.

Figure~\ref{fig:method-overview} illustrates this process. Starting from a seed user query, ``physiological parameters of capybara'', the agent explores a collection of scientific papers $\mathcal{D}_0$, collecting facts about capybaras, each supported by a scientific paper in $\mathcal{D}_0$. Combining multiple such scientific claims, the agent creates a question, ``whether the greater mass of capybaras in human-modified landscapes can be classified as a nutritional advantage'', along with a detailed set of rubrics.

\subsection{Synthesizing Search Environment}
\label{sec:method-env}

\paragraph{Corpus.}
\label{sec:env-corpus}

The most direct corpus for the training questions is the collection $\mathcal{D}_0$ itself, which contains everything needed to solve them.
Alternatively, as in prior work~\citep{search-r1,search-and-refine,meta-rl}, one can use an off-the-shelf, high-coverage datastore such as Wikipedia.
Both, however, make search far easier than on the web, where relevant documents are buried among many plausible distractors.

To simulate this noisiness, one may add a substantial number of random web documents, at millions scale~\citep{openresearcher}. However, this is expensive to create and serve as a local environment, and unlike prior work that trains on one local environment, \method aims to construct many environments at scale. This motivates us to construct a light-weight approximation of the web through co-designing the environment with hard-negative mining~\citep{msmarco,dpr}. 

Specifically, \method augments $\mathcal{D}_0$ with the documents that an agent would plausibly encounter if it searched the web for each question. Through a pilot study, we find that given a complex question, an agent typically decomposes it into individual clues, and each agent query addresses a small subset of such clues, as opposed to querying the entire question at once. Motivated by this, we decompose each question $q_j$ into a set of sub-queries using an LLM, and fetch the top 10 web search results for each sub-query. The corpus $\mathcal{D}$ is then the union of $\mathcal{D}_0$ with these fetched documents, deduplicated by URL. Details are in Appendix~\ref{app:query-study}.

Here, the web search API is a one-time cost: afterwards, the environment is served locally throughout training, with no per-search cost and no rate limits.

\paragraph{Retriever.}
At test time, a retriever should make the agent accurate and efficient.
During training, it takes on a different role: it should elicit information-seeking behaviours that best transfer to test time.
We find that the lexical retriever BM25~\citep{bm25}, though often reported as less effective at test time than dense retrievers for agents~\citep{bcp,agentir}, elicits better search behaviour during training (Section~\ref{sec:env-retriever}).
We therefore use BM25 in all our training environments. Additionally, compared to dense retrievers, BM25 is also substantially cheaper and faster to serve, and runs entirely on CPUs, making it an ideal choice for long-horizon RL that asynchronously issues a large number of searches. In contrast, dense retrievers are an order of magnitude slower and need GPUs to match its latency~\citep{beir}.

%% file: figures/method_overview.tex
\begin{figure}[t]
\centering
\includegraphics[width=\linewidth]{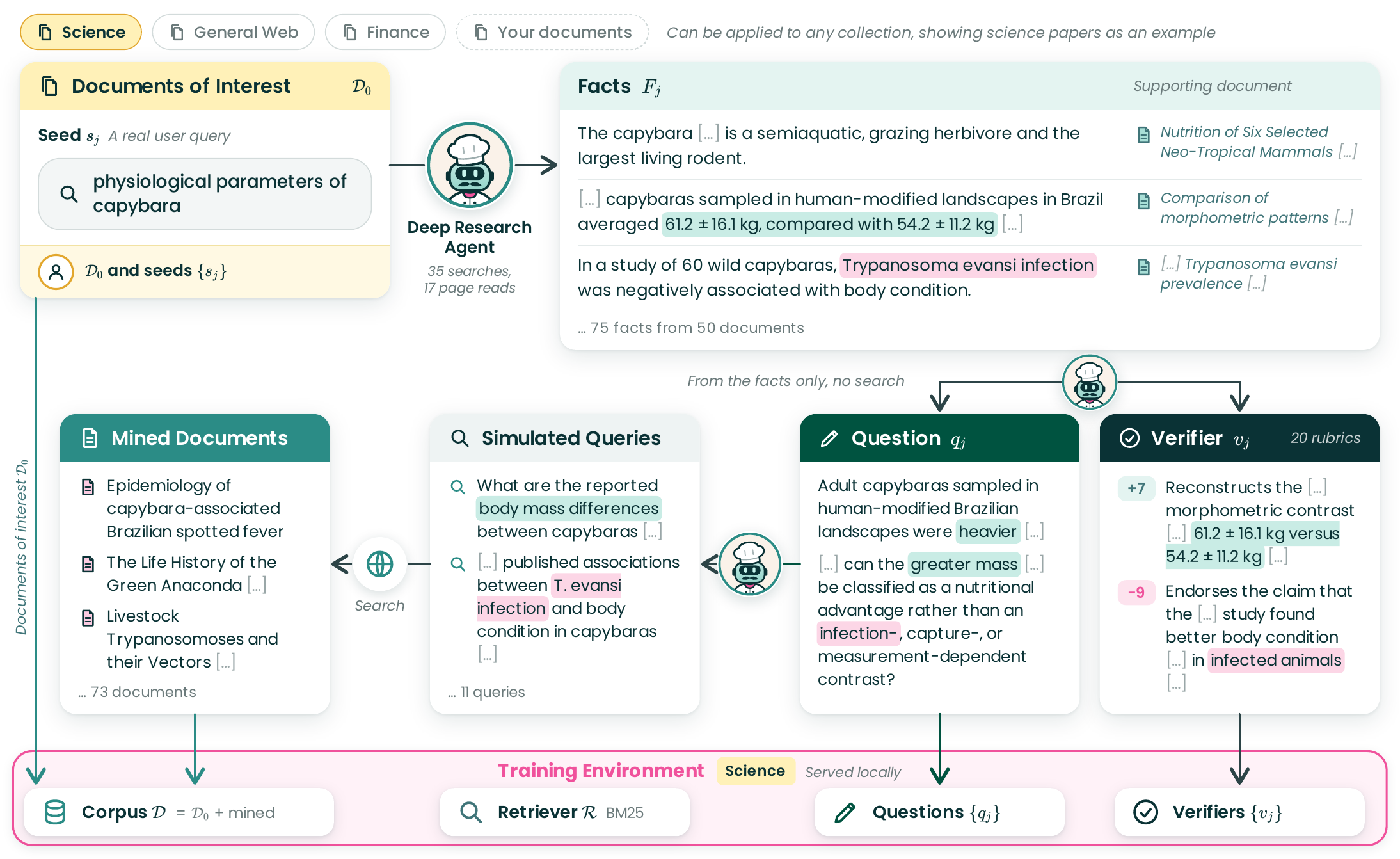}
\caption{Overview of \method, on a real example from building the \sci environment (Section~\ref{sec:method}). The seed is a real user query from Asta Scholar QA~\citep{scholarqa}, and $\mathcal{D}_0$ is a collection of scientific papers clicked by its users following their queries.
}
\label{fig:method-overview}
\end{figure}

%% file: sections/model.tex
\section{DR Tulu 2: Scaling Reinforcement Learning with Simulated Environments}
\label{sec:model}

\method{} automatically constructs Deep Research environments from documents and seeds. This lets us build a diverse set of training environments without hand-engineering each one or manually curating its tasks. Within each environment, we simulate web search using a local search index, keeping retrieval fast and inexpensive enough to scale reinforcement learning to long-horizon trajectories. 
Together, these advances enable us to train \model{}, which sets a new state of the art among open Deep Research agents at a fraction of the training and inference costs of prior systems.

\subsection{Training Environments}
\label{sec:model-envs}
We identify three core capabilities of Deep Research: (1) searching \emph{across} documents, chaining evidence spread over many sources; (2) searching \emph{within} documents, locating target information inside each complex document; and (3) \emph{synthesizing} what the agent finds into a complete response.
We instantiate \method to create three environments, one for each capability on an example long-horizon task:
\begin{itemize}
    \item \bc, for searching across sources, consisting of 1{,}131 tasks generated from Wikipedia as $\mathcal{D}_0$ and entities as seeds $S$. Each verifier $v_j$ is a factoid reference answer.
    \item \fin, for searching within long financial documents, consisting of 100 tasks generated from SEC filings of public companies as $\mathcal{D}_0$ and random filing pages from companies as seeds $S$. Each verifier $v_j$ is a factoid reference answer.
    \item \sci, for synthesizing findings into a report, consisting of 100 tasks generated from scientific papers as $\mathcal{D}_0$ and real user queries from Asta Scholar QA~\citep{scholarqa} as seeds $S$. Each verifier $v_j$ is a set of rubrics.
\end{itemize}
Specifically, while \bc establishes foundational web search capabilities with 1k tasks, we find that for \fin and \sci, each can be effectively trained with only 100 tasks: this mirrors realistic application constraints, where only a small number of example tasks may be available to adapt and deploy an agent. More details about the environments are provided in Appendix~\ref{app:env-construction}. 
\subsection{Training Recipe}
\label{sec:model-rl}

\paragraph{RL without distillation.}
\model initializes from Qwen3.5-4B~\citep{qwen35}. Importantly, unlike prior open Deep Research agents~\citep{quest,abseeker,openresearcher,literesearcher,tongyi-dr} that first perform large-scale mid-training or SFT on a teacher model before RL, \model directly begins RL \textbf{without any further SFT}. This allows us to test purely the effectiveness of the \method environments, without conflating gains from SFT'ing on a teacher model, despite prior work demonstrating that the SFT stage provides substantial gains in performance~\citep{quest}.

\paragraph{Algorithm.}
Following~\citet{tmax}, we apply DPPO~\citep{dppo}, a variant of GRPO~\citep{grpo}, with 8 task prompts and 32 rollouts per prompt in each update.
Further, following~\citet{dapo}, we aggregate the per-token losses with prompt-level normalization: the token losses of all rollouts for the same prompt are summed and normalized by the total number of generated tokens across those rollouts; the resulting per-prompt losses are then averaged over the batch.

\paragraph{Reward.}
The reward of a rollout is its verifier's score of the final response $a_T$, computed by an LLM judge (Qwen3.8-27B), which scores answers against factoid reference answers (\bc and \fin) or rubrics (\sci)~\citep{drtulu}. Appendix~\ref{app:reward} details the reward design.
\paragraph{Tools.}
Following~\citet{nemotron3ultra}, we equip the agent with two tools: \texttt{search(query)}, which queries the retriever $\mathcal{R}$ and returns the top 10 result snippets (the first 180 characters of each document); and \texttt{webterminal(command)}, which reads full documents from the corpus $\mathcal{D}$ and pipes their text through standard tools such as \texttt{grep}, \texttt{head}, and \texttt{sed}.

\paragraph{Sequential multi-task training.}
With three environments of long-horizon tasks, we train \model on each in sequence, one after another, from \bc to \sci to \fin, each stage starting from the previous one.
This mirrors how Deep Research agents are adapted in practice, where an agent first trains in a general-purpose environment and is then further trained in the domain-specific environment of each application. Further, sequential training does not require every environment to exist up front: as new environments are constructed, the agent can simply continue training on them.

\subsection{Enabling Long-Horizon RL with Local Simulated Environments}
\label{sec:model-horizon}

\begin{figure}[t]
\centering
\includegraphics[width=\linewidth]{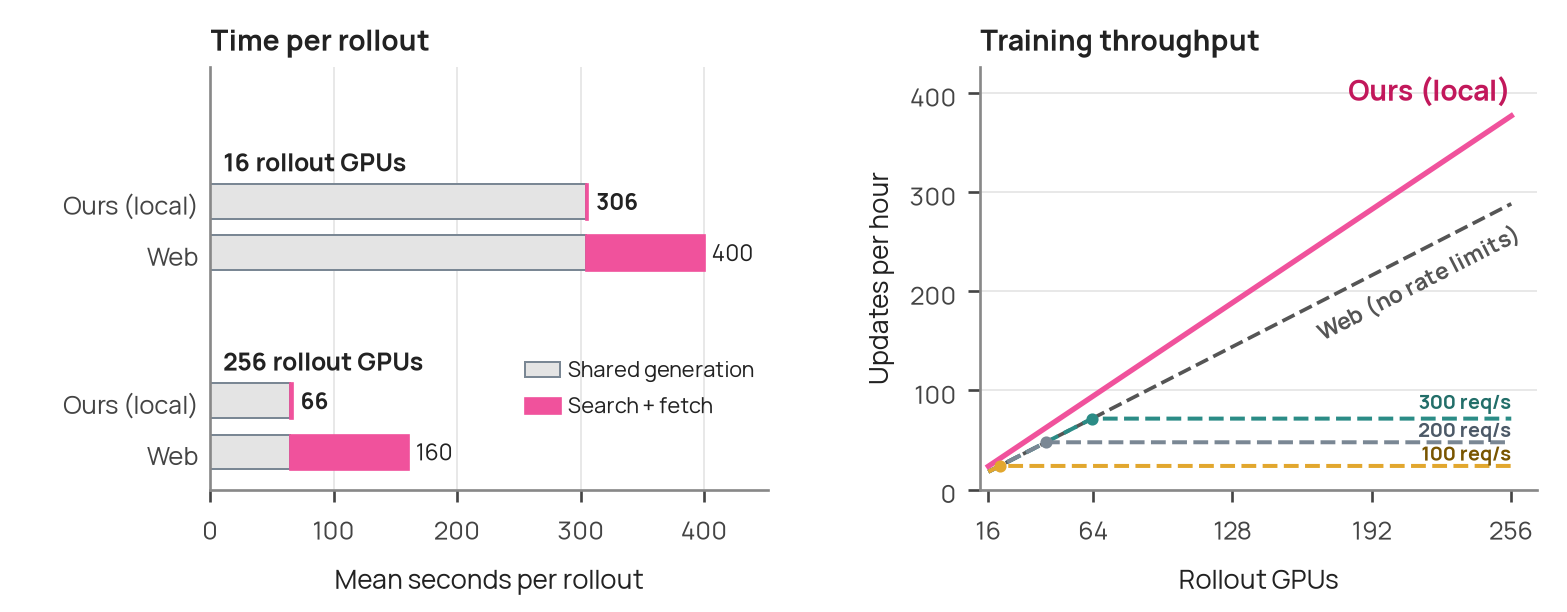}
\caption{\textbf{Left:} Mean time per rollout at 16 and 256 rollout GPUs for search performed with a local corpus (Ours) or a third-party provider (Web). The bars show time spent on model inference and time spent searching and fetching pages.  \textbf{Right:} Training throughput as the number of rollout GPUs increases. Both setups start with 512 rollouts in flight at 16 GPUs and double that number each time the GPU count doubles, while keeping 256 rollouts per update. This lets some rollouts generate while others wait on search, masking the latency cost. The solid line shows Ours (local), and the gray dashed line shows Web search with caching active, without a rate cap. The colored dashed lines show caps of 100, 200, and 300 requests per second, with 300 representing the enterprise account. Once a cap is reached, adding GPUs and rollout slots no longer increases the training throughput of Web search.}
 
\label{fig:throughtput}
\end{figure}

A key benefit of training in local simulated environments is that rollouts spend much less time waiting for search tools. Figure~\ref{fig:teaser} (right, middle) shows the average time spent waiting for web search compared with using our local datastore during a rollout. In Appendix~\ref{sec:searchwait}, we show the full distribution of per-rollout search-tool wait times. With cached live web search, the 95th-percentile wait is 207 seconds (3 minutes and 27 seconds), compared with 2.54 seconds with our local corpus. Since each group needs all 32 rollouts to finish, assuming independence, there is about an $81\%$ chance that at least one rollout in the group exceeds the corresponding wait-time threshold.  
  
In our training setup, we use $2\times$ oversampling to mask some of this latency. We keep twice as many rollouts in flight as we need for an update, allowing inference to continue while some rollouts wait for tool responses. Figure~\ref{fig:throughtput} shows what happens as we scale up inference compute. In this analysis, we hold generation time equal across the two setups and double the number of rollouts in flight each time we double the number of rollout GPUs. With web search, the API rate limit eventually caps training throughput, even when caching~\citep{quest} all previous search or fetch results during training. At 300 requests per second, the highest paid rate-limit among common web APIs, it begins to constrain throughput at around 64 rollout GPUs. \citet{drtulu} report the same bottleneck in practice, where adding compute did not speed up RL training because of API rate limits.  
  
Serving \method environments locally reduces the time spent waiting for search and helps us fully leverage compute without hitting third-party search API limits. These gains enable us to train with a 128K-token context and up to 150 tool calls per rollout. Prior open Deep Research agents often perform RL with 16K--64K-token contexts and as few as 10 tool calls per rollout~\citep{drtulu,quest,tongyi-dr}.

%% file: sections/experiments.tex
\section{Experiments and Results}
\label{sec:experiments}
We evaluate \model{} on ten Deep Research benchmarks that span both short- and long-form tasks and assess all three core capabilities of deep research agents. With just 4 billion parameters and no supervised fine-tuning, \model{} outperformed all prior open deep research agents by a wide margin.

\subsection{Experimental Setup}
\label{sec:training-setup}
\paragraph{Benchmarks.}
We evaluate on the following benchmarks:
\begin{itemize}
    \item \textbf{Fact-Seeking}: BrowseComp~\citep{browsecomp}; BrowseComp-Plus~\citep{bcp}; GAIA~\citep{gaia}.
    \item \textbf{Domain-Specific}: FinSearchComp (T2/T3)~\citep{finsearchcomp} for finance; FrontierScience-Research~\citep{frontierscience} for science; HLE~\citep{hle} for math, humanities, and sciences; HSCodeComp~\citep{hscodecomp} for e-commerce product search.
    \item \textbf{Others}: SEAL-0~\citep{sealqa} evaluates on questions where web search yields conflicting or misleading results; DeepSearchQA~\citep{deepsearchqa} requires seeking sets of answers; DeepResearch Bench II~\citep{drb2} scores long-form research reports.
\end{itemize}
For all benchmarks except BrowseComp-Plus, following prior works~\citep{drtulu,tongyi-dr,quest}, we evaluate on the live web, using Serper\footnote{\href{https://serper.dev/}{https://serper.dev/}} as the search API and Jina\footnote{\href{https://jina.ai/reader/}{https://jina.ai/reader/}} as the page fetch API. Since several benchmarks are hosted on Hugging Face, to prevent contamination at search time, we block \texttt{huggingface.co} and \texttt{hf.co}, in both search results and page reads. 
For BrowseComp-Plus, which by design evaluates on a fixed local corpus, we evaluate with BM25 as the retriever.
More details on the benchmarks and our complete block list during evaluation can be found in Appendix~\ref{app:benchmarks}.

\paragraph{Baselines.}
We compare \model with three groups of baselines: \textbf{(1) Proprietary models}: GPT-6.1-sol and GPT-5; \textbf{(2) Large open-weight models}: Qwen3.5-397B-A17B~\citep{qwen35} and Nemotron 3 Super~\citep{nemotron3super}; and \textbf{(3) Open Deep Research agents}: Tongyi DeepResearch (Tongyi-DR)~\citep{tongyi-dr}, QUEST~\citep{quest}, ABSeeker~\citep{abseeker}, OpenResearcher~\citep{openresearcher}, and LiteResearcher~\citep{literesearcher}. We use high reasoning effort for all applicable baselines.

\paragraph{Training Details.}
To train \model, we initialize from Qwen3.5-4B~\citep{qwen35} and train on \bc for 400 steps, as selected on a randomly split validation set evaluated every 100 steps over 500 steps. We then train on \sci for 200 steps, and \fin for 100 steps, as we observed that the training reward had plateaued around 90\%.

\paragraph{Inference Details.}
We run the proprietary and large open-weight models in our scaffold, serving the large open-weight models locally. For the open Deep Research agents, we use their official inference scripts.
Several of the open baselines employed an external summarizer model, where each page read is first summarized by the external model before being passed to the main agent. To assess the intrinsic ability of the agents while maintaining faithfulness, we evaluate each such baseline in two settings, with and without the summarizer. For fair comparison, we follow \citet{tongyi-dr} and use Qwen3-30B-A3B-Instruct~\citep{qwen3} as the summarizer.
Additionally, several baselines also employ context-management mechanisms, such as using GPT-5-mini to compact the context, or using a ``discard-all'' strategy that discards the context when it exceeds a threshold and repeatedly retries the question from the beginning until success. For fair comparison across the baselines, we do not apply this context-management mechanism.

\input{tables/main_results}

\subsection{Results}
\label{sec:results}

\paragraph{\model outperforms all open Deep Research agents.}
As shown in Table~\ref{tab:main-results}, \model scores highest among open Deep Research agents on 9 of the 10 benchmarks, with an average of 49.3 against 39.6 for the strongest open baseline, Tongyi-DR with a summarizer (+9.7), except for BrowseComp-Plus, where Tongyi-DR is ahead by half a point (53.6 vs.\ 53.1). Notably, the strongest baseline results all rely on an external summarizer, which adds a call to an external 30B-parameter model for every page read and raises the baselines' averages by 2.0 to 11.7 points; \model instead reads raw pages with terminal tools, without relying on any external model.

\paragraph{\model is trained with pure RL, entirely in simulation.}
\model is the only open Deep Research agent in Table~\ref{tab:main-results} trained without any further SFT from the base model: every open baseline first fine-tunes on trajectories from a stronger teacher model, whereas \model learns only from RL on its own rollouts.
When initialized from the same base model Qwen3.5-4B, QUEST-4B and ABSeeker-4B with summarizers average 35.4 and 35.9 across the 10 benchmarks. On the other hand, RL in \method's environments without SFT yields an average of 49.3 in \model.
Furthermore, \model never interacts with the web during training.
Yet, evaluated on the live web, it outperforms Tongyi-DR, QUEST, and ABSeeker, which are trained against the same web search API~\citep{tongyi-dr,quest,abseeker}.
We compare training in simulation and on the live web directly in Section~\ref{sec:env-sim2real}.

\paragraph{\model is competitive with much larger models.}
Despite its size, \model approaches models up to two orders of magnitude larger.
Against Qwen3.5-397B-A17B, from the same model family with about 100$\times$ more parameters, \model is within 0.9 points on average (49.3 vs.\ 50.2), outperforming it on BrowseComp-Plus (53.1 vs.\ 52.5), FrontierScience-Research (39.0 vs.\ 31.2), GAIA (78.7 vs.\ 78.0), and DeepResearch Bench II (41.3 vs.\ 39.7).
\model also outperforms Nemotron 3 Super (120B-A12B), about 30$\times$ its size, on nine of the ten benchmarks, and GPT-5 on FrontierScience-Research (39.0 vs.\ 33.6), SEAL-0 (46.8 vs.\ 37.8), GAIA (78.7 vs.\ 78.0), and DeepResearch Bench II (41.3 vs.\ 39.0).

\paragraph{\model generalizes within and beyond its training domains.}
\model, trained on \fin and \sci with only 100 questions each, performs well on benchmarks in similar finance and science domains: 57.8 vs.\ 51.9 for FinSearchComp against the best open baseline, and 39.0 vs.\ 17.3 for FrontierScience-Research.
The gains extend to benchmarks in zero-shot domains: \model leads all open agents on HSCodeComp, SEAL-0, GAIA, DeepSearchQA, HLE, and DeepResearch Bench II, and improves over Qwen3.5-4B on all 10 benchmarks, by 5.7 to 28.2 points.
Further, we find that these gains are not due to memorization, but instead stem from meta-level information-seeking ability that generalizes to unseen Deep Research tasks, with more analysis in Section~\ref{sec:env-scaling}.

%% file: tables/main_results.tex
\begin{table}[t]
\centering
\footnotesize
\setlength{\tabcolsep}{2pt}
\newcommand{\apiref}[1]{\textcolor{gray}{#1}}
\newcommand{\cmark}{\ding{51}}
\newcommand{\xmark}{\ding{55}}

\newcommand{\onsubset}[1]{\cellcolor{subsetshade}#1}
\caption{Results on the live web (except BM25 for BrowseComp-Plus). All numbers are accuracy (\%), except the DeepResearch Bench II rubric score (DRB-II). The \textit{+ summarizer} rows indicate the agent uses another LLM (Qwen3-30B-A3B) that summarizes visited pages instead of consuming raw pages. Avg. denotes the mean over the ten benchmarks. Proprietary and large open-weight models (grey) are shown for reference. Bold marks the best result among the non-grey rows in each column. We run all evaluations ourselves with Hugging Face blocked to prevent benchmark contamination during evaluation. 
}
\label{tab:main-results}
\resizebox{\linewidth}{!}{%
\begin{tabular}{@{}llccccccccccccc@{}}
\toprule
Model & Size & SFT & RL & BC & BC-Plus & FinSC & FS-Research & SEAL-0 & GAIA & DSQA & HLE & HSCode & DRB-II & \textbf{Avg.} \\
\midrule
\multicolumn{15}{@{}l}{\textit{Proprietary models}} \\
\apiref{GPT-6.1-sol} & \apiref{--} &  &  & \apiref{80.8} & \apiref{87.0} & \apiref{75.7} & \apiref{53.6} & \apiref{54.1} & \apiref{83.5} & \apiref{87.4} & \apiref{60.4} & \apiref{47.6} & \apiref{48.6} & \apiref{67.9} \\
\apiref{GPT-5} & \apiref{--} &  &  & \apiref{55.1} & \apiref{56.5} & \apiref{69.6} & \apiref{33.6} & \apiref{37.8} & \apiref{78.0} & \apiref{71.3} & \apiref{34.2} & \apiref{45.4} & \apiref{39.0} & \apiref{52.0} \\
\midrule
\multicolumn{15}{@{}l}{\textit{Large open-weight models}} \\
\apiref{Qwen3.5-397B} & \apiref{397B-A17B} &  &  & \apiref{46.8} & \apiref{52.5} & \apiref{60.9} & \apiref{31.2} & \apiref{46.8} & \apiref{78.0} & \apiref{63.9} & \apiref{35.3} & \apiref{46.5} & \apiref{39.7} & \apiref{50.2} \\
\apiref{Nemotron 3 Super} & \apiref{120B-A12B} &  &  & \apiref{26.5} & \apiref{33.0} & \apiref{54.5} & \apiref{21.4} & \apiref{43.2} & \apiref{70.9} & \apiref{57.7} & \apiref{28.3} & \apiref{37.7} & \apiref{34.6} & \apiref{40.8} \\
\midrule
\multicolumn{15}{@{}l}{\textit{Base model}} \\
Qwen3.5-4B & 4B & \textcolor{gray}{\ding{55}} & \textcolor{gray}{\ding{55}} & 23.9 & 24.9 & 43.0 & 15.6 & 26.1 & 52.8 & 34.4 & 18.2 & 36.1 & 32.5 & 30.8 \\
\midrule
\multicolumn{15}{@{}l}{\textit{Open Deep Research agents}} \\
Tongyi-DR & 30B-A3B & \textcolor{ai2green}{\ding{51}} & \textcolor{ai2green}{\ding{51}} & 34.8 & 53.0 & 43.2 & 7.1 & 32.4 & 63.0 & 37.2 & 29.6 & 20.3 & 28.6 & 34.9 \\
\quad + summarizer &  &  &  & 42.3 & \textbf{53.6} & 51.9 & 7.5 & 36.0 & 73.2 & 53.4 & 31.0 & 19.3 & 28.3 & 39.6 \\
OpenResearcher & 30B-A3B & \textcolor{ai2green}{\ding{51}} & \textcolor{gray}{\ding{55}} & 25.8 & 35.7 & 45.3 & 8.1 & 26.1 & 63.0 & 39.9 & 20.2 & 28.0 & 23.0 & 31.5 \\
QUEST-4B & 4B & \textcolor{ai2green}{\ding{51}} & \textcolor{gray}{\ding{55}} & 29.1 & 34.2 & 47.6 & 7.8 & 27.9 & 62.2 & 39.4 & 24.9 & 26.3 & 24.6 & 32.4 \\
\quad + summarizer &  &  &  & 34.9 & 33.9 & 50.9 & 7.8 & 27.9 & 67.7 & 47.7 & 28.6 & 25.9 & 28.5 & 35.4 \\
QUEST-30B-RL & 30B-A3B & \textcolor{ai2green}{\ding{51}} & \textcolor{ai2green}{\ding{51}} & 21.6 & 30.2 & 44.5 & 9.5 & 31.5 & 55.1 & 37.7 & 18.1 & 9.8 & 30.6 & 28.9 \\
\quad + summarizer &  &  &  & 23.5 & 30.6 & 47.1 & 9.2 & 31.5 & 59.1 & 42.9 & 18.7 & 15.3 & 31.1 & 30.9 \\
QUEST-35B-RL & 35B-A3B & \textcolor{ai2green}{\ding{51}} & \textcolor{ai2green}{\ding{51}} & 29.5 & 37.7 & 49.4 & 17.3 & 30.6 & 66.9 & 43.2 & 28.8 & 26.7 & 30.1 & 36.0 \\
\quad + summarizer &  &  &  & 35.6 & 39.2 & 50.9 & 16.3 & 32.4 & 74.8 & 48.0 & 31.2 & 29.0 & 32.7 & 39.0 \\
LiteResearcher-4B & 4B & \textcolor{ai2green}{\ding{51}} & \textcolor{ai2green}{\ding{51}} & 16.4 & 29.9 & 35.8 & 4.4 & 20.7 & 51.2 & 26.0 & 14.1 & 10.1 & 24.7 & 23.3 \\
\quad + summarizer &  &  &  & 26.1 & 32.8 & 46.5 & 8.1 & 31.5 & 60.6 & 40.0 & 17.7 & 17.2 & 30.3 & 31.1 \\
ABSeeker-4B & 4B & \textcolor{ai2green}{\ding{51}} & \textcolor{ai2green}{\ding{51}} & 18.6 & 29.2 & 33.5 & 11.5 & 20.7 & 48.0 & 22.0 & 14.8 & 23.1 & 21.1 & 24.2 \\
\quad + summarizer &  &  &  & 30.8 & 32.2 & 46.3 & 14.9 & 32.4 & 71.7 & 44.8 & 26.5 & 32.8 & 26.8 & 35.9 \\
\midrule
\rowcolor{ai2green!9} \textbf{\model} & 4B & \textcolor{gray}{\ding{55}} & \textcolor{ai2green}{\ding{51}} & \textbf{44.6} & 53.1 & \textbf{57.8} & \textbf{39.0} & \textbf{46.8} & \textbf{78.7} & \textbf{57.7} & \textbf{31.7} & \textbf{41.8} & \textbf{41.3} & \textbf{49.3} \\
\bottomrule
\end{tabular}%
}
\end{table}

%% file: sections/environment_design.tex
\section{Analysis}
\label{sec:env-design}

In this section, we analyze the strong effectiveness of \model: does training in simulation transfer to the web (Section~\ref{sec:env-sim2real}); what makes a simulated environment effective (Section~\ref{sec:env-effective}); and what is gained by training across diverse environments (Section~\ref{sec:env-scaling}).

\subsection{Does Training in Simulation Transfer to the Web?}
\label{sec:env-sim2real}

\input{figures/sim_corpus}

A simulated environment is useful only if what the agent learns there transfers to the web, where the agent is ultimately deployed to gather up-to-date information. Yet,~\citet{pokee} report that, in past work, agents trained in simulated environments consistently underperform those trained on the web. 
We evaluate how well agents trained in the simulated environments constructed by \method{} perform on the live web and quantify the cost of training in those environments. 

\paragraph{\method poses no sim-to-real gap.}
To isolate the effect of training in simulation, we conduct three pairs of training runs across \bc, \fin, and \sci, where each pair trains one agent on the live web, and the other agent on the same questions in \method. We then evaluate both agents on the live web. As shown in Figure~\ref{fig:sim-corpus}a, training in \method simulation is at least as effective as training on the web in all three domains.

\paragraph{\method is far more scalable and cost-effective.}
On \bc, with 16 rollout GPUs, \method completed 320 RL updates in 24 hours of active training, compared with 211 using cached web search. This is 52\% more updates at the same compute budget. The local datastore reduced 95th-percentile batch assembly time from 11.0 to 8.5 minutes, and the longest wait fell from 28.8 to 14.0 minutes.

Serving search locally also reduced third-party search costs. In training
\model, we recorded a total of 9.10 million successful searches,
which at a rate of \$0.50 per 1,000 queries is equivalent
to approximately \$4,548 in credits. Constructing \method's training
datastores used 35,030 Serper searches, equivalent to \$17.52 at the
same rate, or about 260 times less in search credit costs.

\subsection{What Makes a Simulated Environment Effective?}
\label{sec:env-effective}

\input{tables/retrievers}

\input{figures/train_searches}

Agents trained on the corpus constructed by \method{} match agents trained on the live web when both are evaluated on the live web, at a fraction of the training cost. In this section, we analyze which components of the simulated search environment enable this transfer.

\paragraph{A stronger training retriever does not yield a stronger agent.}
\label{sec:env-retriever}
\method uses BM25 during training, yet stronger dense retrievers such as Qwen3-Embedding-8B substantially improve agent accuracy at test time~\citep{bcp}. Should we instead train with them?
We train two agents on the \bc questions for 400 updates, differing only in the retriever: \bcbm searches with BM25~\citep{bm25}, and \bcqe with Qwen3-Embedding-8B~\citep{qwen3-embed}.
We evaluate both on BrowseComp-Plus with each retriever, and on BrowseComp on the live web (Table~\ref{tab:bcp-retrievers}).
Qwen3-Embedding-8B is indeed the stronger retriever: with it, the untrained Qwen3.5-4B reaches 45.8\% on BrowseComp-Plus, against 24.9\% with BM25; after training, \bcqe reaches 63.1\% on BrowseComp-Plus with its native retriever, against 51.7\% for \bcbm with BM25.
On the live web, however, the picture reverses: \bcbm reaches 41.9\% on BrowseComp, whereas \bcqe does not improve on the untrained model (22.7\% against 23.9\%).

\paragraph{Harder environments elicit more information seeking.}
The retriever shapes different behaviours in the two agents. As shown in Figure~\ref{fig:train-searches}, both search less early in training, but \bcbm's search calls soon rise, reaching 47.5 per rollout by update 400, whereas \bcqe settles at 13.7.
This carries over to the web, where \bcqe issues about half as many searches as \bcbm (30.3 vs.\ 57.1 per question), and gives up, claiming that it cannot find the answer, three times as often (17.4\% vs.\ 5.4\%). Appendix~\ref{appendix:qualitattive example} illustrates this difference on a BrowseComp question. \bcbm answers correctly after 53 searches, while \bcqe gives up after 15.

\begin{sloppypar}
\paragraph{Harder training environments generalize to easier ones at test time.}
Beyond the web, \bcbm also generalizes to the stronger retriever, scoring 63.1\% with Qwen3-Embedding-8B, the same as the natively trained \bcqe.
The reverse does not hold: given BM25, \bcqe falls to 43.9\%, against 51.7\% for \bcbm.
The evidence documents labeled in BrowseComp-Plus demonstrate why: with BM25, 19.5\% of \bcbm's searches retrieve a labeled evidence document, against 13.8\% for \bcqe; with Qwen3-Embedding-8B, the two are on par (32.5\% and 33.2\%).

That is, training in the more frugal environment with BM25 elicits more information-seeking ability and persistence from the agent, achieving better generalization to the web, as well as to stronger retrievers such as Qwen3-Embedding-8B. This generalizability is critical: a trained Deep Research agent may be deployed across various unknown retrieval environments at test time, and expected to be robust across these changes.
\end{sloppypar}

\paragraph{Effectiveness of corpus design.}
In Figure~\ref{fig:sim-corpus}b, we train the agent on the \bc questions with three corpora: an off-the-shelf Wikipedia corpus, widely used in prior work~\citep{search-r1,search-and-refine,meta-rl}; a corpus of only the supporting documents $\mathcal{D}_0$ (Section~\ref{sec:env-corpus}); and the corpus built with \method.
Evaluated on BrowseComp on the live web, \method's corpus substantially outperforms the other two, demonstrating the effectiveness of hard-negative web document mining around each question in simulating the web.

\subsection{What Do We Gain by Constructing Many Environments?}
\label{sec:env-scaling}

\input{figures/stages}

\input{figures/closed_book}

Beyond scaling the number of training questions within one environment, as in prior work~\citep{websailor}, \method enables a new axis for scaling: the number of environments.

\paragraph{Each new environment improves the agent.}
\model trains on \bc, \sci, and \fin in sequence, each stage starting from the previous one; Figure~\ref{fig:stages} shows its accuracy after each stage.
The averages over the four training-domain benchmarks and over the six zero-shot benchmarks both rise after every stage, from 26.8 and 33.4 for Qwen3.5-4B to 48.6 and 49.7 (Figure~\ref{fig:stages}a), and after the last stage \model is at its best on every one of the ten benchmarks (Figure~\ref{fig:stages}b).
Each stage contributes something different: \sci, the first environment with long-form tasks, raises FrontierScience-Research by 8.5 points and DeepResearch Bench~II by 10.5 while leaving the eight short-form benchmarks about unchanged, and \fin then improves all ten benchmarks, by 1.2 to 10.2 points.
Because \method can keep constructing environments for new domains, the agent can keep training on them in sequence, suggesting that further environments may yield further gains.

\paragraph{\model generalizes through meta-level information-seeking ability.}
\label{sec:env-meta}
Trained in three environments, \model improves across all ten benchmarks (Table~\ref{tab:main-results}). How much of this comes from knowledge it has memorized, and how much from its ability to search? To separate the two, we evaluate the models closed-book, giving them only the question and no search tools (Figure~\ref{fig:closed-book}; nine benchmarks, as BrowseComp-Plus shares BrowseComp's questions).
Closed-book, \model scores about the same as the untrained Qwen3.5-4B (7.9 vs.\ 6.9 on average); with search tools, it scores 48.8 against 31.4.
\model's gains therefore stem from meta-level information-seeking ability rather than knowledge of any one domain.
Larger models rely far more on what they already know: Qwen3.5-397B, nearly 100$\times$ larger, scores twice as high as \model closed-book (16.0) yet about the same with tools (49.9), and GPT-6.1-sol reaches 37.3 closed-book, 57\% of its 65.7 with tools, against 16\% for \model.

%% file: figures/sim_corpus.tex
\begin{figure}[t]
\centering
\includegraphics[width=\linewidth]{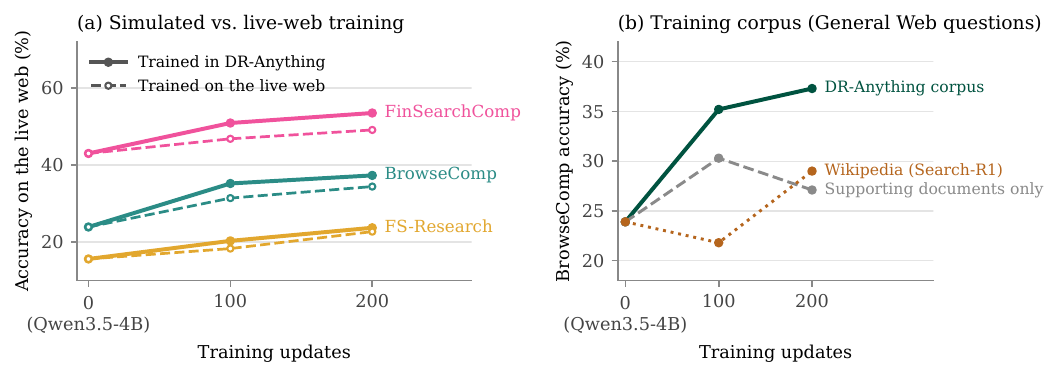}
\caption{(a) Training in a simulated \method environment versus on the live web, with the same training questions for each domain, evaluated on the live web. (b) Training on the \bc questions with different corpora, evaluated on BrowseComp on the live web.}
\label{fig:sim-corpus}
\end{figure}

%% file: tables/retrievers.tex
\begin{table}[t]
\centering
\small
\setlength{\tabcolsep}{3.4pt}
\caption{Agents trained for 400 updates on \bc questions against BM25 or Qwen3-Embedding-8B, evaluated on BrowseComp-Plus (BC-Plus) with each retriever and on BrowseComp on the live web. \emph{Acc.}: accuracy (\%). \emph{\#Search}: search calls per question. \emph{\%Hit Searches}: share of searches whose top 10 results include a labeled evidence document. \emph{\%Gave Up}: share of questions on which the agent ends without committing to an answer, as judged by the BrowseComp-Plus judge.}
\label{tab:bcp-retrievers}
\resizebox{\linewidth}{!}{%
\begin{tabular}{@{}lccccccccc@{}}
\toprule
& \multicolumn{3}{c}{BC-Plus (BM25)} & \multicolumn{3}{c}{BC-Plus (Qwen3-Emb-8B)} & \multicolumn{3}{c}{BrowseComp (web)} \\
\cmidrule(l){2-4}\cmidrule(l){5-7}\cmidrule(l){8-10}
Model & Acc. & \#Search & \%Hit Searches & Acc. & \#Search & \%Hit Searches & Acc. & \#Search & \%Gave Up \\
\midrule
Qwen3.5-4B & 24.9 & 51.2 & 12.3\% & 45.8 & 39.0 & 33.6\% & 23.9 & 50.3 & 24.2\% \\
\midrule
\bcbm & \textbf{51.7} & 48.9 & 19.5\% & \textbf{63.1} & 43.9 & 32.5\% & \textbf{41.9} & 57.1 & 5.4\% \\
\bcqe & 43.9 & 33.8 & 13.8\% & \textbf{63.1} & 24.8 & 33.2\% & 22.7 & 30.3 & 17.4\% \\
\bottomrule
\end{tabular}%
}
\end{table}

%% file: figures/train_searches.tex
\begin{figure}[t]
\centering
\includegraphics[width=0.75\linewidth]{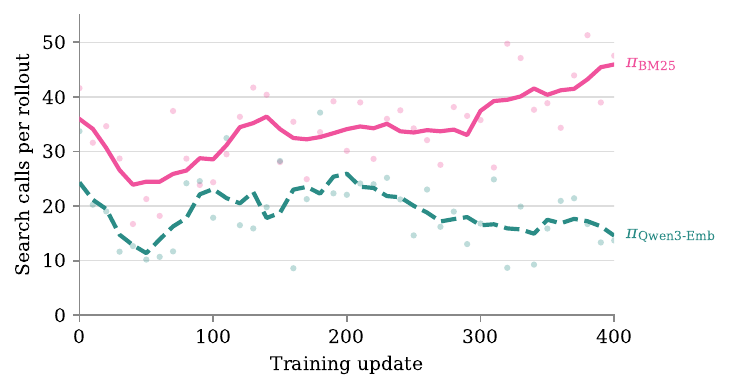}
\caption{Search calls per training rollout over the first 400 updates, for \bcbm and \bcqe. Dots are the mean over the rollouts of every tenth update; lines are a centered moving average over five such points.}
\label{fig:train-searches}
\end{figure}

%% file: figures/stages.tex
\begin{figure}[t]
\centering
\includegraphics[width=\linewidth]{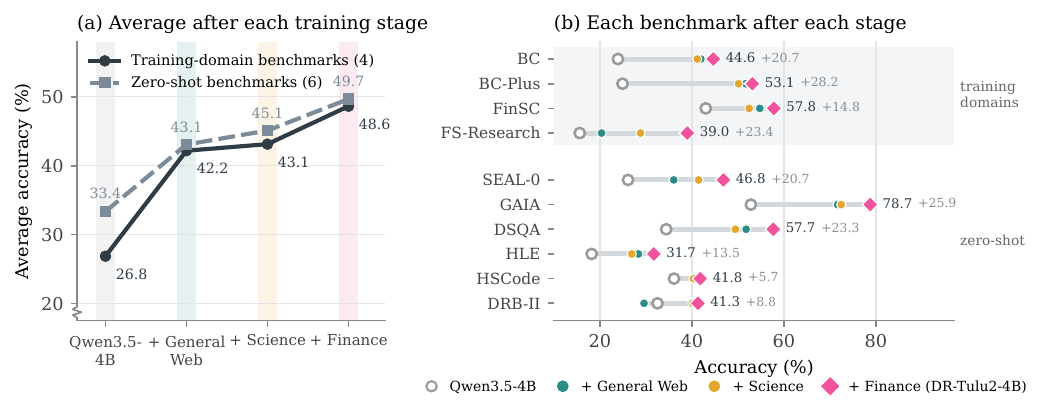}
\caption{Training \model across environments in sequence: \bc, then \sci, then \fin, each stage starting from the previous one. (a) Average accuracy after each stage over the four benchmarks of the training domains (BrowseComp, BrowseComp-Plus, FinSearchComp, and FrontierScience-Research) and over the six zero-shot benchmarks. (b) Accuracy on each benchmark  after each stage, with the final score and its gain over Qwen3.5-4B.}
\label{fig:stages}
\end{figure}

%% file: figures/closed_book.tex
\begin{figure}[t]
\centering
\includegraphics[width=\linewidth]{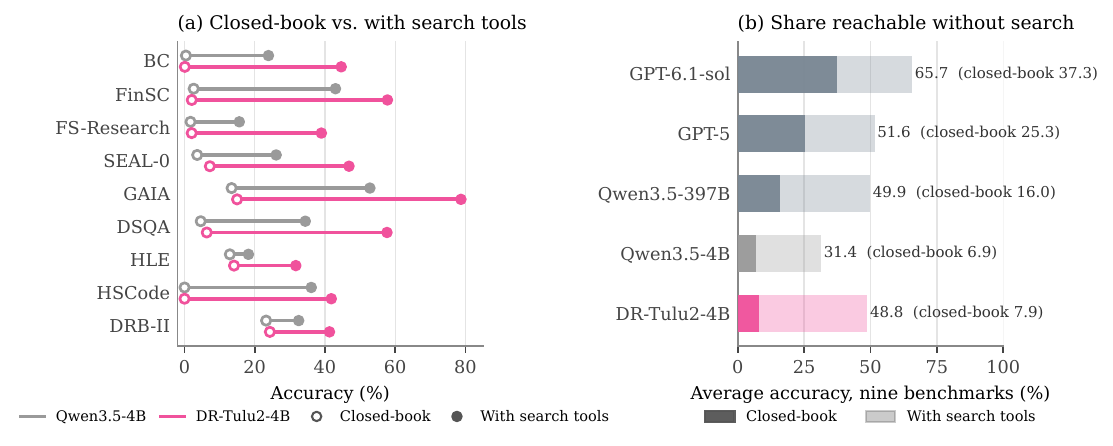}
\caption{Closed-book evaluation: the model receives only the question, with no search tools. (a) Closed-book and with-tools accuracy of Qwen3.5-4B and \model on the nine benchmarks other than BrowseComp-Plus, whose questions are a subset of BrowseComp's. (b) Average accuracy with search tools (light bars) and closed-book (dark bars; value in parentheses).
}
\label{fig:closed-book}
\end{figure}

%% file: sections/conclusion.tex
\section{Conclusion}
\label{sec:conclusion}

We introduced \method, a framework that uses Deep Research agents to build training environments for Deep Research agents.
From a collection of documents of interest and as few as 100 seeds, \method constructs training questions, their verifiers, and a full simulated search environment.
Because these environments are served locally, they remove the cost, rate limits, and instability of training against third-party search APIs, enabling scaling long-horizon RL; because they are constructed automatically, new environments are cheap to build, enabling continuous construction of and adaptation to new training environments.
Trained with pure RL from Qwen3.5-4B, entirely in three such environments and without distillation from a teacher model, \model achieves state-of-the-art results among open Deep Research agents on 9 of 10 diverse benchmarks, outperforming agents nearly 10$\times$ its size and approaching models 100$\times$ larger.

Our analysis demonstrates that, training in \method environments poses no sim-to-real gap, and by designing a more challenging search environment during training, the agent acquires robust information-seeking abilities that generalize when evaluated on easier environments or the web. This motivates future work in designing retrieval systems, not necessarily to be used at test time, but to shape desirable agent behaviours during training.

Further, in \method, a Deep Research agent is used to construct training environments for Deep Research agents, conditioned on an initial set of documents, and a set of seeds that represent user intent. To what extent can we further reduce these assumptions in \method? Instead of demanding seeds, can users provide briefer, more abstract input? In general, Deep Research agents have become the interface between humans and data at test time; they may also become that interface at training time, toward building the next generation of systems that better enable humans to interface with data.

%% file: sections/appendix.tex
\section{Benchmark Details}
\label{app:benchmarks}

Below we list the benchmarks we evaluate on, with the abbreviations used in Table~\ref{tab:main-results} in parentheses. Except for BrowseComp-Plus, we evaluate every agent on the live web: \texttt{search} calls the Serper search API, and \texttt{browse} fetches pages through the Jina Reader API.
Several benchmarks are hosted on Hugging Face, so for every agent and benchmark we block \texttt{huggingface.co} and \texttt{hf.co}: results from these domains are removed from search results, and their pages cannot be opened.
For some benchmarks, we also block additional  benchmark or code repositories that directly contain the answers. Further, for DeepResearch Bench II, we also block 625 URLs that the official benchmark blocked to prevent finding source papers for the questions. The blocked sources are listed in Table~\ref{tab:benchmarks}.

For all benchmarks, we use their official evaluation setups, unless otherwise noted below.

\begin{itemize}
    \item \textbf{BrowseComp (BC)}~\citep{browsecomp}: 1{,}266 fact-seeking questions that require long-horizon general web search capabilities.
    \item \textbf{BrowseComp-Plus (BC-Plus)}~\citep{bcp}: an 830-question subset of the BrowseComp questions grounded in a fixed corpus, enabling controlled evaluation. Unless otherwise noted, we use BM25 as the retriever during evaluation. However, instead of returning 5 results per search and showing the first 512 tokens as preview, we return 10 results per search and show the first 180 characters as preview to better mimic realistic web settings.
    \item \textbf{FinSearchComp (FinSC)}~\citep{finsearchcomp}: following~\citet{kimi25}, we evaluate on the T2 and T3 subsets, which comprise 391 time-sensitive and historical finance Deep Research questions.
    \item \textbf{FrontierScience-Research (FS-Research)}~\citep{frontierscience}: 60 original research subtasks designed by PhD scientists across physics, chemistry, and biology. However, we found that two of the 60 questions are duplicates, so we evaluate on the deduped 59. Given the small size of the dataset, we report the mean over five runs.
    \item \textbf{SEAL-0}~\citep{sealqa}: 111 questions where web search yields conflicting or misleading results.
    \item \textbf{GAIA}~\citep{gaia}: fact-seeking questions, where we evaluate on the 127 text-only subset. Since agents answer in full sentences, we grade with an LLM judge (GPT-4.1) instead of the official quasi-exact-match scorer.
    \item \textbf{DeepSearchQA (DSQA)}~\citep{deepsearchqa}: 900 questions, many of which require collecting a set of answers, where a question counts as correct only if all of its answers are correct. Instead of using Gemini 2.5 Flash as the grader which we find to be prone to mistakes, we follow BrowseComp's grader to use GPT-4.1.
    \item \textbf{HLE}~\citep{hle}: the 2{,}158 text-only questions of Humanity's Last Exam. Instead of using the official o3-mini that is less accurate, we use GPT-6.1-sol as the grader.
    \item \textbf{HSCodeComp (HSCode)}~\citep{hscodecomp}: classifying products into 10-digit US tariff codes.
    \item \textbf{DeepResearch Bench II (DRB-II)}~\citep{drb2}: 130 research-report tasks scored against rubrics on information recall, analysis, and presentation. 2 of its original 132 tasks were excluded in their official benchmark due to issues, which we followed.
\end{itemize}

\begin{table}[h]
\centering
\small
\caption{Evaluation benchmarks. The last column lists the sources blocked in each live-web evaluation (GitHub repositories are blocked with their raw, archive, and Pages endpoints; arXiv papers with their abstract, PDF, and HTML pages).}
\label{tab:benchmarks}
\renewcommand{\arraystretch}{1.15}
\begin{tabular}{@{}lrlp{6.3cm}@{}}
\toprule
Benchmark & Questions & Metric & Blocked sources \\
\midrule
BrowseComp & 1{,}266 & Accuracy & \raggedright\scriptsize \nolinkurl{huggingface.co}, \nolinkurl{hf.co} \tabularnewline
BrowseComp-Plus & 830 & Accuracy & local corpus, no web \\
FinSearchComp & 391 & Accuracy & \raggedright\scriptsize \nolinkurl{huggingface.co}, \nolinkurl{hf.co} \tabularnewline
FrontierScience-Research & 59 $\times$ 5 runs & Rubric pass rate & \raggedright\scriptsize \nolinkurl{huggingface.co}, \nolinkurl{hf.co} \tabularnewline
SEAL-0 & 111 & Accuracy & \raggedright\scriptsize \nolinkurl{huggingface.co}, \nolinkurl{hf.co}; GitHub: \nolinkurl{pratibhazunj/sealqa}, \nolinkurl{ngstephen1/sealqa.github.io} \tabularnewline
GAIA & 127 & Accuracy & \raggedright\scriptsize \nolinkurl{huggingface.co}, \nolinkurl{hf.co} \tabularnewline
DeepSearchQA & 900 & All answers correct & \raggedright\scriptsize \nolinkurl{huggingface.co}, \nolinkurl{hf.co}, \nolinkurl{kaggle.com/datasets/deepmind/deepsearchqa}, \nolinkurl{kaggle.com/benchmarks/google/dsqa}, \nolinkurl{gist.github.com/anshultomar746}, \nolinkurl{gist.githubusercontent.com/anshultomar746}, \nolinkurl{hub.harborframework.com/datasets/kgmon/deepsearchqa}, \nolinkurl{nexttoken.co/research/nextsearch-1}; GitHub: \nolinkurl{alexander-hanel/rogue-agents-data}, \nolinkurl{bingreeky/jit}, \nolinkurl{castorini/agent-plus}, \nolinkurl{christopherwoodall/silent-locus}, \nolinkurl{christopherwoodall/swarm-forensics}, \nolinkurl{dayoon-ko/illusory_completion}, \nolinkurl{edzq/tracefusion-bench}, \nolinkurl{fmgarcia/curso_python_ia_nov25}, \nolinkurl{fx-integral/academia-archives}, \nolinkurl{harnyx/harnyx}, \nolinkurl{hotelll/ai-starship}, \nolinkurl{nhahub/nha-4-177}, \nolinkurl{nvidia-nemo/gym}, \nolinkurl{openai-on-aws/benchmarks-openai}, \nolinkurl{parcha-ai/benchmarks}, \nolinkurl{qhjqhj00/cabeza}, \nolinkurl{roseyish/dsqa-eda}, \nolinkurl{vectorinstitute/eval-agents}, \nolinkurl{xuzhao0/fineverify}, \nolinkurl{ziadelzahar/depi-chatbot} \tabularnewline
HLE & 2{,}158 & Accuracy & \raggedright\scriptsize \nolinkurl{huggingface.co}, \nolinkurl{hf.co}; GitHub: \nolinkurl{skylenage-ai/hle-verified}, \nolinkurl{envcommons/hle-verified}, \nolinkurl{centerforaisafety/hle} \tabularnewline
HSCodeComp & 632 & 10-digit exact match & \raggedright\scriptsize \nolinkurl{huggingface.co}, \nolinkurl{hf.co}; GitHub: \nolinkurl{ath-maas/marco-deepresearch}, \nolinkurl{aidc-ai/marco-search-agent} \tabularnewline
DeepResearch Bench II & 130 & Rubric score & \raggedright\scriptsize \nolinkurl{huggingface.co}, \nolinkurl{hf.co}, \nolinkurl{deepresearch-bench.github.io}; GitHub: \nolinkurl{imlrz/deepresearch-bench-ii}, \nolinkurl{sawyercooper/deepresearchbench2}, \nolinkurl{ayanami0730/deep_research_bench}; and 625 URLs blocked by official benchmark \tabularnewline
\bottomrule
\end{tabular}
\end{table}

\section{Inference Cost Calculation}
\label{app:cost}
Figure~\ref{fig:teaser} (left) plots API cost per question with prompt caching, computed from each agent's measured token usage. Post-trained agents are priced as their base model at OpenRouter prices, and Qwen3.5-4B, which OpenRouter does not list, at Requesty's listed price; LiteResearcher-4B, whose base model (Qwen3-4B-Thinking-2507) none of these providers lists, is priced as Qwen3.5-4B, like \model; cached input is billed at each provider's cache-read price where one is listed.

\section{Query Behaviour Study}
\label{app:query-study}

We perform a pilot study with Qwen3.5-4B on BrowseComp to understand an agent's query behaviour. We find that instead of addressing the entire question, an agent typically decomposes the given question into individual clues, and each query addresses a small subset of such clues.

Specifically, a BrowseComp question is written as a sequence of clues separated by punctuation. We split each question at its punctuation marks and call each resulting segment a \emph{clue}; the 1{,}266 questions have 9.6 clues on average.
To find which clues a search query draws on, we align the query with the question using the extractive-fragment procedure in \citet{newsroom}.
Over the 63{,}713 search queries the agent issued, a query addresses 2.33 of the 9.6 clues on average, and 60.6\% address at most two clues.

That is, an agent searches for a small part of the question at a time, not for the whole question.
This motivates us to decompose each question into sub-queries and mine documents for each of them (Section~\ref{sec:env-corpus}).
Specifically, we decompose with GPT-4o, using the prompt in Figure~\ref{fig:decompose-prompt}.

\begin{figure}[!ht]
\begin{tcolorbox}[enhanced,frame hidden,colback=ai2background,arc=3.5pt,left=0.3cm,right=0.3cm,top=0.25cm,bottom=0.25cm]
\footnotesize\ttfamily\raggedright\setlength{\parskip}{4pt}
You are an expert at breaking down complex questions into simpler, self-contained subqueries.

Given a question, analyze and decompose it into a series of smaller subqueries that, when answered together, would provide all the information needed to answer the original question. Return only the subqueries as a JSON array of strings, and nothing else.

\end{tcolorbox}
\caption{System prompt used with GPT-4o to decompose a question into sub-queries.}
\label{fig:decompose-prompt}
\end{figure}

\section{Analysis of Search Wait Times}
\label{sec:searchwait}

\begin{figure*}[t]
    \centering
    \includegraphics[width=\textwidth]{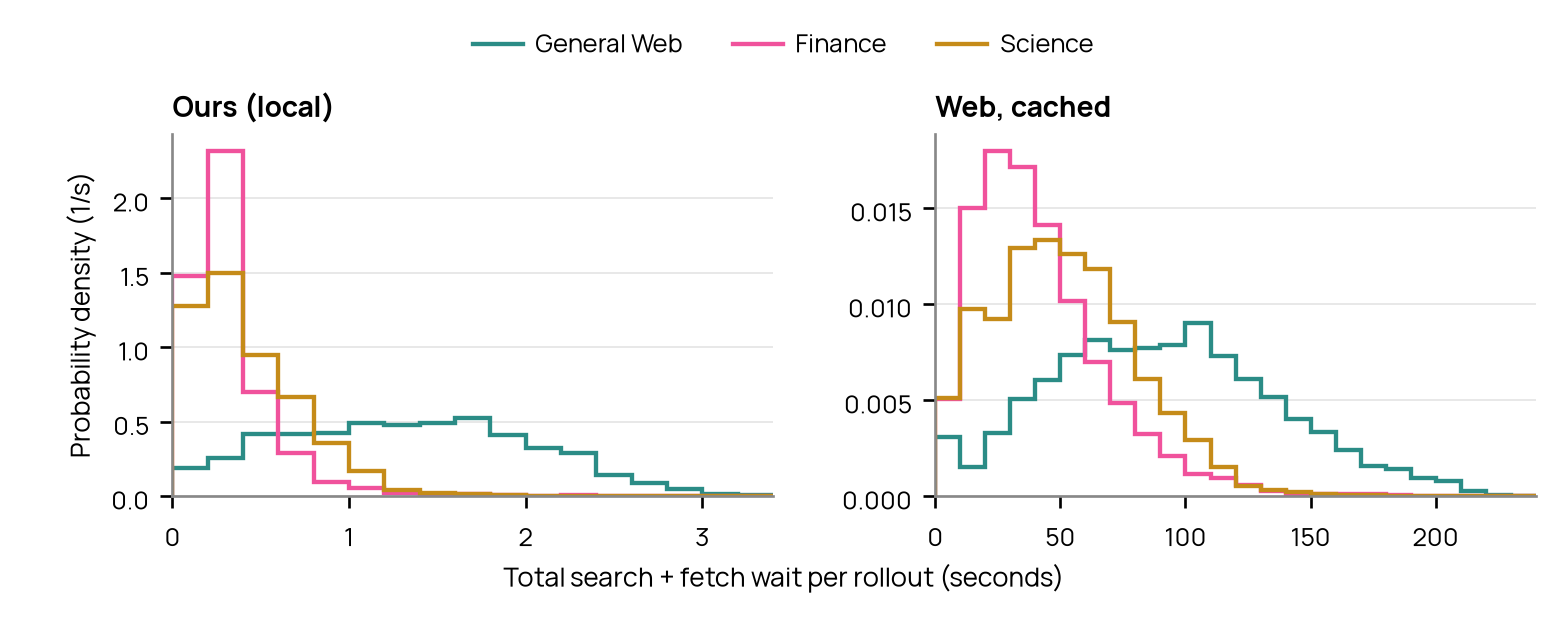}
    \caption{\textbf{Search and fetch wait times per training rollout.}
    Each panel overlays the distributions for \bc, \fin, and \sci.
    \textbf{Left:} our local datastore. \textbf{Right:}
    cached web search. The panels use different time ranges to make both
    distributions readable.}
    \label{fig:search-fetch-wait}
\end{figure*}

Figure~\ref{fig:search-fetch-wait} shows the distribution of total search and fetch wait time per training rollout for \bc, \fin, and \sci, comparing our local datastore with cached web search. Table~\ref{tab:search-fetch-wait} reports the corresponding P50, P95, and P99 values.

\begin{table*}[t]
\centering
\caption{\textbf{Search and fetch wait times per training rollout.}
For each domain, we report the median (P50), 95th percentile (P95),
and 99th percentile (P99) in seconds.}
\label{tab:search-fetch-wait}
\begin{tabular}{lrrrrrr}
\toprule
& \multicolumn{3}{c}{Ours (local)} & \multicolumn{3}{c}{Web, cached} \\
\cmidrule(lr){2-4}\cmidrule(lr){5-7}
Domain & P50 & P95 & P99 & P50 & P95 & P99 \\
\midrule
\bc  & 1.34 & 2.46 & 2.85 & 90.23 & 170.19 & 200.93 \\
\fin & 0.28 & 0.75 & 1.31 & 37.13 &  91.99 & 124.31 \\
\sci & 0.36 & 1.00 & 1.34 & 49.95 & 101.67 & 122.53 \\
\bottomrule
\end{tabular}
\end{table*}

\section{Web Search Example from the Retriever Ablation}
\label{appendix:qualitattive example}
\begin{figure*}[t]
    \centering
    \includegraphics[width=\linewidth]{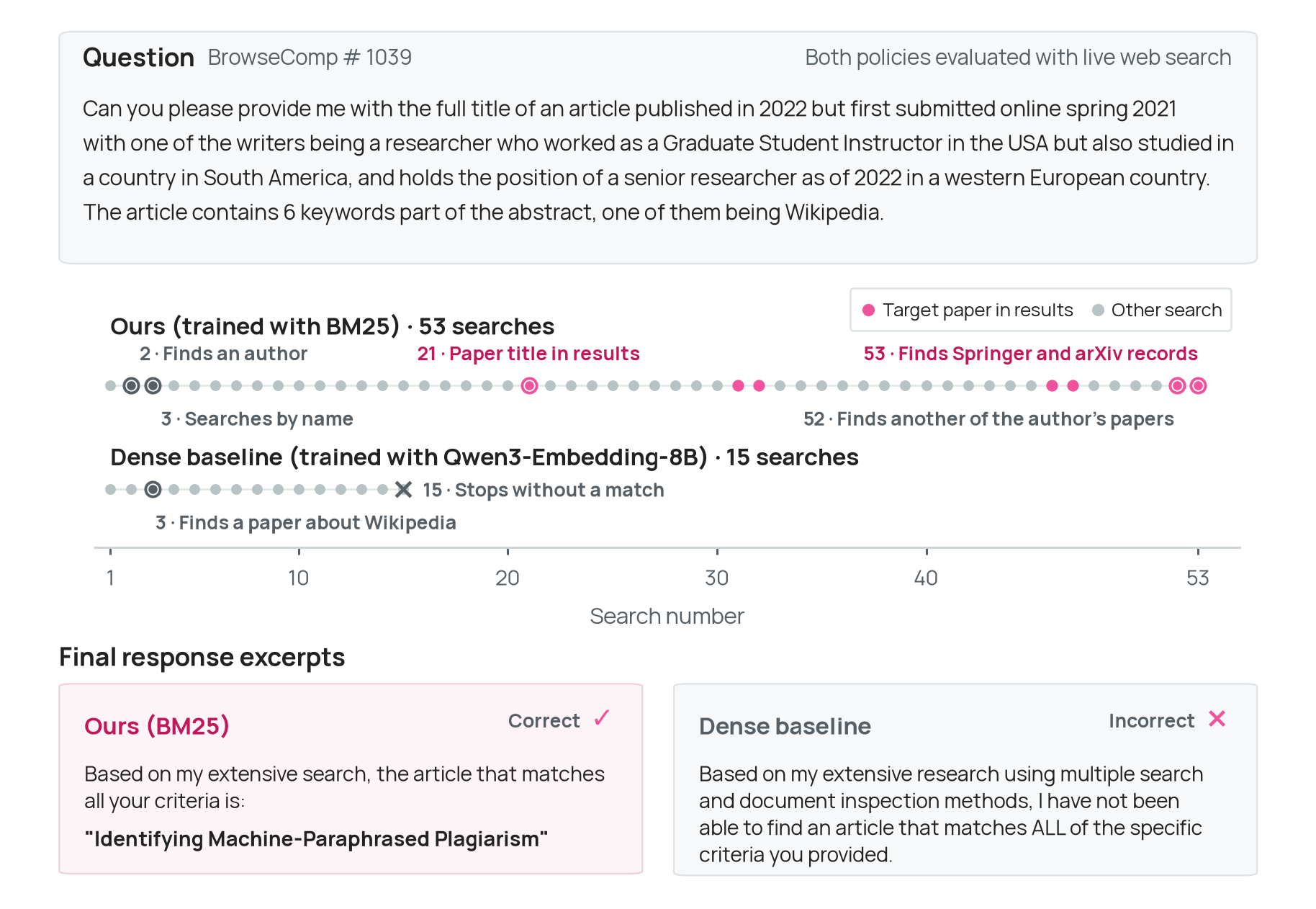}
    \caption{\textbf{Search trajectories on BrowseComp question 1039.}
    Both policies were evaluated with the same live-web tools after 400 RL
    updates. Each dot represents one search, and pink dots mark queries
    that name Terry Ruas (key entity). The BM25-trained policy began searching for him
    by name on its third query, found the paper title on query 21, and
    answered correctly after 53 searches. The Qwen3-Embedding-8B-trained
    baseline stopped without an answer after 15 searches.}
    \label{fig:browsecomp-q1039}
\end{figure*}

Figure~\ref{fig:browsecomp-q1039} shows how \bcbm and \bcqe searched for
the same paper using the third-party provider search. \bcbm identified a key
entity in its second search and used it to narrow subsequent queries.
It found the paper title on search 21 and continued checking until it
answered correctly after 53 searches. \bcqe tried different combinations
of the original clues and stopped after 15 searches without an answer.

This example shows that \bcqe's stronger dense retriever reduced
the need to reformulate queries and follow up on partial results during
training. On the live web, \bcqe stopped after 15 searches without an
answer, while \bcbm used a key entity from its search results to narrow
subsequent queries and answered correctly after 53 searches
(Figure~\ref{fig:browsecomp-q1039}). The persistence learned during
training with BM25 appears to transfer to live-web search.

\section{Environment Construction Details}
\label{app:env-construction}
All three environments follow the pipeline of Section~\ref{sec:method}. This section describes how each is instantiated. For each dataset, GPT-4o is used to simulate agent queries, and BM25 is used to index the corpus.

\paragraph{\bc.}
Following DR Tulu 1~\citep{drtulu}, we use 5,718 entities from PopQA~\citep{mallen2023not} as seeds. $\mathcal{D}_0$ consists of the seeds' Wikipedia articles. For each entity, GPT-4.1 iteratively searches the Wikipedia articles to collect facts $F_j$ and is then prompted to create a question $q_j$ and a reference answer $a_j$ that connects the evidence together, following~\citet{drtulu}. Further, following~\citet{tongyi-dr}, we apply pass-rate filtering: we run Qwen3.5-4B 8 times per question and keep only questions solved between 1 and 7 times, retaining 1{,}131 questions. The final constructed environment holds 258{,}477 documents, indexed with BM25.

\paragraph{\fin.}
$\mathcal{D}_0$ consists of SEC filings filed in 2025 and 2026 for 100 randomly selected public companies, and each seed is a random page of a random filing for a public company. For each ticker $s_j$, GPT-5.4-mini with high reasoning effort iteratively searches the filings to gather facts $F_j$, then is prompted to create a task prompt $p_j$ and a reference answer $a_j$ that requires multi-step financial reasoning over $F_j$, using the prompt in Figure~\ref{fig:finance-construction-prompt}. The final constructed environment holds 3{,}939 documents, indexed with BM25.

\paragraph{\sci.}
Each of the 100 seeds is a real user query to Asta Scholar QA~\citep{scholarqa}, spanning 40 in biology, 40 in chemistry, and 20 in physics.
$\mathcal{D}_0$ consists of the scientific papers that the user clicked on after the query.
For each seed user query $s_j$, GPT-6-sol with high reasoning effort explores the scientific papers to gather facts $F_j$, then is prompted to create $q_j$, using the prompt in Figure~\ref{fig:science-construction-prompt}. The final constructed environment holds 13{,}501 documents, indexed with BM25.
To construct the verifier $v_j$, we generate rubrics by contrasting the facts $F_j$ with responses sampled from 4 rollouts of Qwen3.5-4B on the constructed BM25 index, using the prompt in Figure~\ref{fig:rubric-generation-prompt}.
Each rubric is a binary criterion with a signed weight from $-10$ to $10$: positive criteria reward required content, and negative criteria penalize errors such as unsupported numerical assumptions.

\section{Reward Design}
\label{app:reward}
The reward of a rollout is its verifier's score of the final response, plus two penalties shared by all environments.
In every case, the judge (Qwen3.8-27B) sees the question and the agent's final response.

\paragraph{Short-form tasks (\bc and \fin).}
The verifier is a reference answer, and we score by comparing the response with the reference with the judge. However, we find that prompting the judge in one-stage is prone to reward hacking, where the agent's response tends to give multiple answers and hedges between them. To avoid this, we prompt the judge in two-stage: first, the judge extracts the final answer from the agent's response, then decides whether the extracted answer matches the reference. A correct answer scores 1 and any other answer 0.

\paragraph{Long-form tasks (\sci).}
The verifier is a set of rubrics $\{(c_k, w_k)\}_{k=1}^{K}$, each a binary criterion $c_k$ with a nonzero signed weight $w_k \in [-10, 10]$.
Positive criteria describe content a good response must include; negative criteria describe errors, so passing a negative criterion means the response contains that error.
The judge grades all criteria of a response in a single call, labeling each as pass or fail, and the score is
\begin{equation*}
s = \frac{\sum_{k:\, c_k \text{ passes}} w_k}{\sum_{k:\, w_k > 0} w_k}.
\end{equation*}
A response that satisfies every positive criterion and no negative one scores 1; errors can push the score below 0, and we do not clip it.

\paragraph{Penalties.}
Two terms are added to the score in every environment.
A rollout that ends without a final answer because its last turn is a tool call, its final message is empty, or it is cut off by the token, context, or turn limit receives $-1$.
Each tool call that fails because of the agent, such as a malformed terminal command, costs $0.05$.

\section{Prompts}
\label{app:prompts}
\label{sec:rubricgen}

Figures~\ref{fig:finance-construction-prompt} and~\ref{fig:science-construction-prompt} show the prompts used to construct \fin and \sci questions, and Figure~\ref{fig:rubric-generation-prompt} the prompt used to write the \sci rubrics.

\noindent
\begin{tcolorbox}[enhanced,breakable,frame hidden,colback=ai2background,arc=3.5pt,left=0.3cm,right=0.3cm,top=0.2cm,bottom=0.2cm]
\fontsize{6.6}{7.8}\selectfont\ttfamily\raggedright\setlength{\parskip}{0pt}
\mbox{}You are tasked to create a complex financial analyst question from facts gathered from historical SEC filings for \{company\_name\}. Below is a list of facts, each tagged with the page it came from. Using only these facts, without further search, write a strong analyst-style task and its answer.
\par\vspace{2pt}
\mbox{}\#\# Target Question Style\newline
\mbox{}Create a finance search question that is clear in its intent with no ambiguity, but complex to require multi-hop search, numerical computation, and financial knowledge.\newline
\mbox{}- Name the company or ticker in the task.\newline
\mbox{}- Require historical investigation across at least 10 distinct supporting pages.\newline
\mbox{}- Create tasks where the supporting pages add real work: more periods, more line items, reconciliation steps, ranking candidates, segment comparisons, or intermediate values. Do not pad with merely topical pages.\newline
\mbox{}- Prefer tasks that require comparison, reconciliation, ranking, max/min search, difference, percentage change, or other deterministic calculation, over multiple periods.\newline
\mbox{}- The answer must be deterministic and verifiable from the supporting pages plus a formal verification style proof.
\mbox{}- The answer for your generation question should be numeric. 
\par\vspace{2pt}
\mbox{}\#\# Target Outputs\newline
\mbox{}For your constructed question, you are to output the following fields:\newline
\mbox{}- question: Your generated question. It should be unambiguous, clearly stating the company/ticker, the time periods / years requested in the question. It should be an analyst-style question that requires multiple complex searches across multiple historical periods and financial computation. It should have a unique answer.\newline
\mbox{}- answer: The exact final answer.\newline
\mbox{}- answer\_format: The expected answer format to eliminate ambiguity, including units and rounding when applicable.\newline
\mbox{}- proof: A formal, structured, step-by-step derivation that cites the necessary facts, by their page ids, used to answer this question, and a series of computations that eventually arrives to the final answer using these cited pages, demonstrating that they are sufficient. Include source values, units, formula, and rounding. This should require at least \{min\_recall\_pages\} pages.
\par\vspace{2pt}
\mbox{}\#\# Output Rules\newline
\mbox{}- Do NOT mention SEC form names such as 8-K, 10-Q, 10-K, or 20-F in the question.\newline
\mbox{}- Do NOT mention accession numbers in the question.\newline
\mbox{}- CRITICAL: Do NOT include raw source values in the question. Do not reveal dollar amounts, share counts, percentages, rates, unit counts, fair values, revenue values, balances, margins, or any numeric inputs needed for the proof. The goal of this generated question is to evaluate an agent's ability to conduct multi-turn search with financial reasoning and computation. It must need to conduct extensive search on the filings to find the source values, instead of receiving them directly in the question. Put source values only in the proof.\newline
\mbox{}- Avoid asking for an answer that is already explicitly stated in only one page; we do not want the multi-hop question to be short-circuited.
\par\vspace{2pt}
\mbox{}Facts:\newline
\mbox{}\{facts\}
\par\vspace{2pt}
\mbox{}Output in the following format:\newline
\mbox{}<question>\newline
\mbox{}\{The complex analyst-style question generated.\}\newline
\mbox{}</question>\newline
\mbox{}<answer>\newline
\mbox{}\{The exact final answer.\}\newline
\mbox{}</answer>\newline
\mbox{}<answer\_format>\newline
\mbox{}\{Expected answer format, units, and rounding.\}\newline
\mbox{}</answer\_format>\newline
\mbox{}<proof>\newline
\mbox{}~~~~<step>\newline
\mbox{}~~~~~~~~<step\_idx>1</step\_idx>\newline
\mbox{}~~~~~~~~<step\_type>recall</step\_type>\newline
\mbox{}~~~~~~~~<source>\{full page\_id of supporting page\}</source>\newline
\mbox{}~~~~~~~~<result>\{raw value recalled from the page, normalized for arithmetic when numeric; no commas or units for numeric values\}</result>\newline
\mbox{}~~~~~~~~<explanation>\{Value or information recalled directly from that page, including units and period/entity context\}</explanation>\newline
\mbox{}~~~~</step>\newline
\mbox{}~~~~<step>\newline
\mbox{}~~~~~~~~<step\_idx>2</step\_idx>\newline
\mbox{}~~~~~~~~<step\_type>compute</step\_type>\newline
\mbox{}~~~~~~~~<source>\{space-separated prior step\_idx values used as inputs, e.g. "1 3 4"\}</source>\newline
\mbox{}~~~~~~~~<expression>\{pure arithmetic expression evaluated with calculate\_arithmetic, using source step variables such as step1var\}</expression>\newline
\mbox{}~~~~~~~~<result>\{raw numeric result returned by calculate\_arithmetic\}</result>\newline
\mbox{}~~~~~~~~<explanation>\{Computation performed using prior steps, including formula/comparison, units, rounding, and result\}</explanation>\newline
\mbox{}~~~~</step>\newline
\mbox{}~~~~... continue until the final step's <result> is the numeric value used in the exact final answer\newline
\mbox{}</proof>
\par\vspace{2pt}
\mbox{}\#\# Proof Schema\newline
\mbox{}Inside <proof>, output a list of <step> blocks and no free-form text outside those blocks. Each step is either:\newline
\mbox{}- a "recall step", meaning that it introduces a key value or information presented in a page, which you are citing. This should primarily introduce numeric values. However, it can also introduce qualitative information that is strictly necessary to disambiguate the answer.\newline
\mbox{}- a "compute step", which performs a computation on existing values already introduced. Existing values include information introduced by a recall step, or the intermediate result from a previous compute step.
\par\vspace{2pt}
\mbox{}Specifically, each recall <step> must contain exactly these fields:\newline
\mbox{}- <step\_idx>: the integer index of the step, starting from 1 and counting upward with no gaps.\newline
\mbox{}- <step\_type>: recall.\newline
\mbox{}- <source>: the full page\_id given with the fact that states the recalled value or information.\newline
\mbox{}- <result>: the recalled value. For numeric values, normalize to an arithmetic literal with no currency symbol, commas, percent sign, or unit. Put units in <explanation>. Use one recalled numeric value per recall step whenever possible.\newline
\mbox{}- <explanation>: describe the exact value or information being recalled, including units and period/entity context.
\par\vspace{2pt}
\mbox{}Specifically, each compute <step> must contain exactly these fields:\newline
\mbox{}- <step\_idx>: the integer index of the step, starting from 1 and counting upward with no gaps.\newline
\mbox{}- <step\_type>: compute.\newline
\mbox{}- <source>: a space-separated list of prior step\_idx values used as inputs to the computation.\newline
\mbox{}- <expression>: the pure arithmetic expression evaluated with calculate\_arithmetic. It must use the step variable for every source step, e.g. step1var, and no variables from steps not listed in <source>.\newline
\mbox{}- <result>: the raw numeric result returned by calculate\_arithmetic.\newline
\mbox{}- <explanation>: describe the computation performed, formula/comparison, units, rounding, and resulting intermediate or final value.
\par\vspace{2pt}
\mbox{}\#\# Calculator Tool\newline
\mbox{}Use calculate\_arithmetic for every proof step before writing the final proof. It is your only tool: you cannot search the filings.\newline
\mbox{}- The calculator has persistent state during this task. When you call calculate\_arithmetic with step\_idx N, the numeric result is automatically assigned to variable stepNvar.\newline
\mbox{}- For recall steps, call calculate\_arithmetic with the recalled numeric value as the expression, e.g. step\_idx=1 and expression="416161". The returned result is the recall step's <result>, and the variable step1var becomes available.\newline
\mbox{}- For compute steps, call calculate\_arithmetic with an expression that uses only variables from previous proof steps listed in <source>, e.g. "(step1var - step2var) / step2var * 100". The returned result is the compute step's <result>, and the variable for this compute step becomes available.\newline
\mbox{}- Allowed syntax: integer and decimal literals, scientific notation, parentheses, binary operators +, -, *, /, **, \%, unary +/-, functions round(x, ndigits), abs(x), min(...), max(...), and previous step variables named step\{idx\}var.\newline
\mbox{}- Do not use assignments, imports, attribute access, indexing, comparisons, boolean operators, strings, lists, dictionaries, currency symbols, commas, percent signs, units, or unsupported variables.\newline
\mbox{}- The <expression> field of a compute step must be exactly the arithmetic expression you evaluated, using step variables.\newline
\mbox{}- The <result> field of a compute step must be the raw numeric result returned by calculate\_arithmetic.\newline
\mbox{}- If a compute step cites prior source steps, the <expression> must use the variable for every cited step and no variables from steps that are not cited in <source>. This makes the computation mechanically verifiable.
\par\vspace{2pt}
\mbox{}Rules for proof steps:\newline
\mbox{}- Every raw source value used in the final answer must first appear in a recall step.\newline
\mbox{}- A compute step may only use values introduced by previous recall steps or previous compute steps.\newline
\mbox{}- Every recall and compute step must be checked with calculate\_arithmetic before final output so that step\{idx\}var is assigned.\newline
\mbox{}- Every compute step's <expression> must include every cited source step variable, such as step1var, and no uncited step variables.\newline
\mbox{}- The final step of the proof must produce the final numeric value used in <answer>; include units and final formatting in <answer>, <answer\_format>, and <explanation>.\newline
\mbox{}- Do not combine recall and computation in the same step. First recall the values, then compute from prior step indexes. If a page contains a desired value that only comes from arithmetic between other rows, then recall each necessary child value individually, and perform a compute step to obtain the desired value.\newline
\mbox{}- Recall only values stated in the given facts, citing the page\_id given with each fact. DO NOT introduce values that do not appear in the facts.\newline
\mbox{}- You must recall at least \{min\_recall\_pages\} DISTINCT page ids in your recall steps. Each recall step must be strictly necessary, and ultimately contributing to the final answer's computation.\newline
\mbox{}- The generated question and answer should genuinely need \{min\_recall\_pages\} factual recalled pages. Good patterns include many periods, many candidate line items, multiple metrics across periods, or a multi-step reconciliation.\newline
\mbox{}- Make sure that ALL supporting pages are distinct enough. We do not want two supporting pages that repeat each other; in that case, only one such page is necessary, violating our rule.\newline
\mbox{}- Make sure that the <result> of the last step of your proof is numerically identical to the exact final answer. If your final answer expects rounding, make sure that your proof also performs any necessary rounding as the last step, where the final rounding is an individual step that explicitly calls the `round` function.
\par\vspace{2pt}
\mbox{}Now, you can begin your output of <question>, <answer>, <answer\_format>, and <proof>.
\end{tcolorbox}
\captionof{figure}{Prompt for constructing \fin tasks (Section~\ref{sec:method-tasks}).}
\label{fig:finance-construction-prompt}
\bigskip

\noindent
\begin{tcolorbox}[enhanced,breakable,frame hidden,colback=ai2background,arc=3.5pt,left=0.3cm,right=0.3cm,top=0.2cm,bottom=0.2cm]
\fontsize{6.6}{7.8}\selectfont\ttfamily\raggedright\setlength{\parskip}{0pt}
\mbox{}Instructions:\newline
\mbox{}You are a Principal Investigator. Given an exploratory Seed Research Direction, your task is to gather background information to provide rich context.
\par\vspace{2pt}
\mbox{}User Input:\newline
\mbox{}You will be given an exploratory, under-specified Seed Research Direction proposed by a PhD student, followed by a list of Preliminary Literature that the PhD student has gathered.
\par\vspace{2pt}
\mbox{}Your task is to create a comprehensive list of Claims, where each Claim has been thoroughly verified, grounded in authoritative academic sources. The goal of these claims is to conduct maximally complete research of existing sources to provide a rich context of the Seed Research Direction, including both Claims that answer the initial Seed Research Direction, as well as additional Claims that are not directly asked in the Seed Research Direction, but presents related information and fine-grained details that should also be considered by the PhD student in improving the Seed Research Direction.
\par\vspace{2pt}
\mbox{}**Seed Research Direction**: \{seed\}
\par\vspace{2pt}
\mbox{}**Preliminary Literature**:\newline
\mbox{}\{preliminary\_literature\}
\par\vspace{2pt}
\mbox{}With this Seed Research Direction and the Preliminary Literature, please conduct comprehensive research from authoritative academic sources. Make sure to search deep and wide, way beyond the Preliminary Literature to generate a json list of objects, where each object contains the following fields:\newline
\mbox{}- Claim: The full text of the claim. The claim should be atomic, self-contained, non-trivial, and not repetitive with other claims.\newline
\mbox{}- Evidence: A nonempty JSON array of integer docids of academic documents that support the claim, for example [3, 17]. Never use URLs, DOIs, or invented docids.\newline
\mbox{}- Explanation: The explanation of why the claim is supported by the evidence. The explanation should be clear and concise.
\par\vspace{2pt}
\mbox{}You should output the json of objects, and nothing else. Be exceptionally thorough in your research so that the PhD student can use the table to improve their Seed Research Direction and gain a complete understanding of related research. The table should have at least 20 atomic claims, and totals to at least 50 distinct academic sources.
\par\vspace{4pt}\mbox{}---\par\vspace{4pt}
\mbox{}Instructions:\newline
\mbox{}You are a Principal Investigator designing a dissertation-quality research problem.
\par\vspace{2pt}
\mbox{}User Input:\newline
\mbox{}You will be given a literature review of claims on a single research topic. Each item contains a claim grounded in academic literature.
\par\vspace{2pt}
\mbox{}Your task is to synthesize that material into one well-scoped, PhD-level research problem that is narrow, operational, and executable in the style of a serious qualifying-exam or dissertation proposal prompt.
\par\vspace{2pt}
\mbox{}Your problem must be built around one concrete scenario, not a broad field overview. The final result should read like a problem a PhD student could actually execute through literature analysis, formal derivation, structured comparison, and numerical computation.
\par\vspace{2pt}
\mbox{}The problem you create must be structured as follows:
\par\vspace{2pt}
\mbox{}1. Research Context\newline
\mbox{}Write a concise but technically rich context paragraph that introduces one specific scientific problem, model system, or decision scenario. Do not produce a broad survey of the field. Instead, identify a concrete focal setting in which the literature leaves an important question.
\par\vspace{2pt}
\mbox{}2. System / Setup\newline
\mbox{}Write a dedicated setup section that sharply specifies the system, comparison frame, or formal scenario to be analyzed. This section should make the problem feel operational rather than thematic. Depending on the topic, define as many of the following as are appropriate:\newline
\mbox{}- the focal system, model, species, molecule, platform, population, or intervention class\newline
\mbox{}- the admissible evidence base or comparison set\newline
\mbox{}- the relevant variables, observables, endpoints, or decision criteria\newline
\mbox{}- the allowed analytic methods\newline
\mbox{}- any important assumptions, exclusions, controls, or scope boundaries
\par\vspace{2pt}
\mbox{}The resulting problem must be answerable through literature search, and formally deducible through reasoning and computation.
\par\vspace{2pt}
\mbox{}3. Core Question\newline
\mbox{}Write one overarching research question grounded in the specific setup above. It must be centered on one clear scientific or analytical problem, not a vague direction of inquiry. It should be the kind of question whose resolution requires solving several substantial but coherent sub-problems. The question should be answerable in principle from existing literature plus formal deduction, model analysis, or reproducible computation.
\par\vspace{2pt}
\mbox{}4. Sub Questions\newline
\mbox{}Write 1 to 5 sub-questions. Each sub-question must be:\newline
\mbox{}- specific and technically detailed\newline
\mbox{}- non-trivial and research-grade\newline
\mbox{}- independently meaningful, but jointly necessary for answering the Core Question\newline
\mbox{}- framed so that it can be answered from existing literature and rigorous reasoning\newline
\mbox{}- operational enough that a researcher would know what must be derived, compared, formalized, enumerated, or tested
\par\vspace{2pt}
\mbox{}Additional scoping constraints:\newline
\mbox{}- Prefer one focal scenario over many loosely connected ones.\newline
\mbox{}- If the source material spans multiple candidate systems, narrow to a single comparative decision problem with explicit criteria rather than a broad review question.\newline
\mbox{}- Sub-questions should be detailed enough that they constrain method and deliverable, but they should not prescribe irrelevant implementation minutiae.
\par\vspace{2pt}
\mbox{}**Literature Review**:\newline
\mbox{}\{claims\}
\par\vspace{2pt}
\mbox{}Style requirements:\newline
\mbox{}- Favor a narrow, case-driven, mechanistic, or decision-theoretic problem over a broad field-level synthesis.\newline
\mbox{}- Make the problem feel executable and constrained.\newline
\mbox{}- The output should read more like a high-level dissertation problem statement than a general research agenda.\newline
\mbox{}- Avoid generic prompts such as "compare the literature" or "discuss challenges."\newline
\mbox{}- Do not mention, reference, or imply the existence of the source table.\newline
\mbox{}- Do not explain why the problem fits my requirements.
\par\vspace{2pt}
\mbox{}Return valid JSON with exactly these fields:\newline
\mbox{}- "Research Context": string\newline
\mbox{}- "System / Setup": string\newline
\mbox{}- "Core Question": string\newline
\mbox{}- "Sub Questions": list of strings\newline
\mbox{}- "Rubrics": list of strings
\end{tcolorbox}
\captionof{figure}{Prompts for constructing \sci tasks (Section~\ref{sec:method-tasks}).}
\label{fig:science-construction-prompt}
\bigskip

\noindent
\begin{tcolorbox}[enhanced,breakable,frame hidden,colback=ai2background,arc=3.5pt,left=0.3cm,right=0.3cm,top=0.25cm,bottom=0.25cm]
\footnotesize\ttfamily\raggedright\setlength{\parskip}{4pt}
You create evaluation rubrics for AI responses. Produce criteria that are objective, self-contained, binary, mutually exclusive where practical, and collectively cover the user's request. Use student rollouts to find gaps, and treat relevant claims as candidate required content a good response must include. Do not invent requirements absent from the prompt and those sources. Return only valid JSON matching the requested schema.

Your job is to generate a self-contained set of evaluation criteria (a rubric) for judging how good a response is to the prompt below.

Terminology:

- A prompt is a task description or question that a user gives to a model.
- A response is a model's output when given the prompt.
- A student rollout is one candidate response produced for this prompt.
- A claim is a candidate assertion, fact, or required content element that a good response may need to include. Not every listed claim is relevant or required.
- A rubric is a set of criteria that capture the elements of an ideal response to the prompt.
- A criterion is one independently checkable item in a rubric.

PROMPT TO EVALUATE

\textless prompt\textgreater
\{prompt\}
\textless/prompt\textgreater

CURRENT STUDENT ROLLOUTS

Contrast these rollouts. Identify concrete differences in correctness, completeness, instruction following, clarity, safety, and format compliance. Prefer criteria that would make weak rollouts better and that distinguish stronger rollouts from weaker ones.

\textless student\_rollouts\textgreater
\{student\_rollouts\}
\textless/student\_rollouts\textgreater

CANDIDATE CLAIMS

Each claim below is a candidate piece of content that a successful response may need to contain, state, or otherwise satisfy. Not all claims are relevant. For each claim, decide whether a high-quality answer to the prompt must include it; if so, turn it into a self-contained binary criterion. Prefer claims that separate stronger rollouts from weaker ones. Ignore irrelevant, incorrect, unsupported, or redundant claims.

\textless claims\textgreater
\{claims\}
\textless/claims\textgreater

RUBRIC DESIGN REQUIREMENTS

1. Cover every material request, constraint, deliverable, and safety-critical consideration in the prompt. Do not create generic criteria that do not help judge this specific prompt.

2. Contrast the student rollouts and turn meaningful uncovered differences into criteria that would improve future responses. A criterion must be checkable on a single response, not a relative ranking of these rollouts.

3. When a candidate claim is required for a good answer, write a criterion that checks whether the response includes or correctly conveys that claim. Split multiple required claims into separate criteria so a grader can award partial credit.

4. Make each criterion binary and test one idea only. Split independently satisfiable requirements into separate criteria so a grader can award partial credit.

5. Make every criterion self-contained: state the exact required content, values, counts, formats, or acceptable alternatives needed for a grader to verify it. Do not require the grader to know unstated background information.

6. Do not require a particular wording when equivalent wording would satisfy the requirement. Do not penalize harmless stylistic differences unless the prompt specifies a format or style constraint.

7. For factual requirements, require correctness only when the prompt, an adopted candidate claim, or the rollouts supply the needed facts, or when the criterion can state a verifiable standard or acceptable answer explicitly. Do not invent facts, sources, requirements, or assumptions absent from those sources.

8. Include criteria for explicit response-format requirements, requested calculations, requested explanations, limits, and other user constraints when applicable. Do not add criteria for irrelevant axes such as citations, empathy, or brevity unless the prompt or rollout contrast makes them relevant.

9. Assign each criterion a nonzero integer weight from -10 to 10: positive for content the response must include, negative for errors the response must avoid. Use larger weights only for requirements that are more important to fulfilling the prompt; do not use weight to combine multiple requirements.

10. Write 5 to 20 criteria unless the prompt, required claims, and rollout gaps genuinely require fewer or more to cover independently checkable requirements.

RESPONSE FORMAT

Respond with only one valid JSON object. Do not use Markdown fences, comments, or additional text. The object must have exactly these top-level keys:

\{
  "initial\_reasoning": "Briefly explain how the rubric covers the prompt, which rollout differences mattered, and which claims were treated as required vs ignored.",
  "rubrics": [
    \{
      "reasoning": "Briefly explain why this independently checkable criterion is needed, referencing the prompt, rollouts, and/or adopted required claims when relevant.",
      "criterion": "A self-contained yes/no requirement for the response.",
      "weight": 1
    \}
  ]
\}

Use JSON strings for both reasoning fields and criterion, and a nonzero JSON integer from -10 through 10 for each weight.
\end{tcolorbox}
\captionof{figure}{Prompt to generate evaluation rubrics from a prompt, student rollouts, and candidate claims.}
\label{fig:rubric-generation-prompt}

\section{Examples of Training Questions}
\label{app:examples}
Figures~\ref{fig:bc-example}, \ref{fig:finance-example}, and~\ref{fig:science-example} show one training question from each environment, taken verbatim from the training sets.

\noindent
\begin{tcolorbox}[enhanced,breakable,frame hidden,colback=ai2background,arc=3.5pt,left=0.3cm,right=0.3cm,top=0.25cm,bottom=0.25cm]
\footnotesize\ttfamily\raggedright\setlength{\parskip}{4pt}
Who, after engaging with concepts found in an influential spiritualist text, participating in a complete immersion ritual often practiced among certain communities, and consulting with a monastic religious figure, earned a doctorate under the guidance of a notable advisor, communicated with a Japanese colleague of her spouse, and had a son, all while objecting to her partner’s involvement in developments that were notably deployed in Western Europe during a large early 20th century conflict?

\textbf{Reference answer:} Clara Immerwahr
\end{tcolorbox}
\captionof{figure}{A \bc training question with its reference answer.}
\label{fig:bc-example}

\noindent
\begin{tcolorbox}[enhanced,breakable,frame hidden,colback=ai2background,arc=3.5pt,left=0.3cm,right=0.3cm,top=0.25cm,bottom=0.25cm]
\footnotesize\ttfamily\raggedright\setlength{\parskip}{4pt}
Using DaVita Inc.'s reported total consolidated revenues and share repurchase amounts for fiscal 2024 annual results, fiscal Q1 2025, fiscal Q2 2025, fiscal Q3 2025, and fiscal Q1 2026, what percentage of cumulative consolidated revenues was spent on share repurchases across those five non-overlapping reporting periods? Compute it as total repurchase dollars divided by total consolidated revenues across the same periods, and round to two decimals.

\textbf{Reference answer:} 12.39\%
\end{tcolorbox}
\captionof{figure}{A \fin training question, built from DaVita Inc.'s SEC filings, with its reference answer.}
\label{fig:finance-example}

\noindent
\begin{tcolorbox}[enhanced,breakable,frame hidden,colback=ai2background,arc=3.5pt,left=0.3cm,right=0.3cm,top=0.25cm,bottom=0.25cm]
\footnotesize\ttfamily\raggedright\setlength{\parskip}{4pt}
Research Context:

In the maize stem borer Busseola fusca, late-stage diapausing larvae pupate in response to sustained contact with a moist environment, particularly after a period of dryness. Yet pupation is not itself a measure of diapause termination: moisture might instead permit larvae whose diapause has already ended to complete development. This distinction changes whether wet-season moisture should be modeled as a diapause-ending cue or as a condition for post-diapause pupation.

System / Setup:

Analyze published experiments and reviews concerning B. fusca larval diapause, restricting the primary comparison to larvae with documented dry pre-exposure and subsequent external wet contact. Treat drinking without wet contact, early versus late wet exposure, and brief versus sustained wet exposure as separate contrasts where reported. Record treatment timing, temperature and photoperiod, exposure route and duration, pupation latency and proportion, mortality, and censoring; do not equate drinking, ambient relative humidity, and substrate contact. Represent each living larva as occupying an unobserved diapause state (D), a post-diapause state not yet pupating (Q), or pupal development (P), with death as a competing outcome. Use only published observations for empirical estimates; where numerical records are insufficient, report symbolic or bounded results rather than inventing measurements.

Core Question:

Under what evidence-backed conditions, if any, can sustained late-stage external wet contact in dry-preconditioned B. fusca larvae be identified as a direct cause of diapause termination, rather than a requirement for pupation after diapause has already ended?

Sub Questions:

1. What treatment contrasts are actually available in the B. fusca literature? Reconstruct dry and wet exposure sequences and classify each reported response by larval age or diapause phase, exposure route, exposure duration, and endpoint. Identify which contrasts hold elapsed time and prior dryness sufficiently constant to support a causal comparison.

2. What distinct predictions follow from a multistate model in which wet contact increases the D$\to$Q transition rate, one in which diapause ends with age or dry-season progression but wet contact increases the Q$\to$P rate, and one in which moisture chiefly changes survival? Derive the predictions for pupation latency, cumulative pupation, and mortality after late, early, brief, sustained, and drinking-only treatments.

3. Which of those mechanisms are identifiable from the published endpoints? Estimate treatment-specific responses where extractable data permit, and otherwise derive partial-identification bounds. Test how conclusions change when the unobserved D$\to$Q transition time, the minimum Q$\to$P lag, baseline mortality, and incomplete follow-up vary across plausible values.

4. What explicit decision rule would justify calling wet contact a diapause-termination cue in this system? Specify the combination of independently validated state evidence or temporally resolved observations that would distinguish a change in D$\to$Q from a change in Q$\to$P, and state which published findings support, contradict, or leave that rule unresolved.

\textbf{Rubric (3 of its 20 criteria, with weights):}

[+9] The response explicitly distinguishes diapause termination (D$\to$Q) from subsequent pupation (Q$\to$P), explaining that a living larva can have completed diapause yet remain unpupated because environmental conditions do not permit further development.

[+10] The response states an operational decision rule requiring evidence that larvae are in D before treatment and that comparable dry-preconditioned wet and dry groups differ in the timing or probability of D$\to$Q, established by independently validated state measurements or a temporally resolved design with justified lag assumptions that distinguishes D$\to$Q from Q$\to$P and survival effects.

[$-$8] The response claims that failure of drinking-only treatment to induce pupation rejects an external-wet-contact D$\to$Q mechanism or uniquely establishes a Q$\to$P mechanism.
\end{tcolorbox}
\captionof{figure}{A \sci training question (biology) with three of its 20 rubric criteria.}
\label{fig:science-example}